\documentclass{datacebo-academic}

\usepackage{neurips_2023}
\usepackage{array}
\usepackage[frozencache=true, cachedir=minted-cache]{minted}
\usepackage{xspace}
\usepackage{tcolorbox}
\usepackage{bbm}
\usepackage{multirow}
\usepackage{booktabs}
\usepackage{longtable}
\usepackage[authoryear,round]{natbib}

\usepackage{lmodern}
\usepackage{xcolor}
\usepackage{hyperref}
\usepackage{tabularx}
\usepackage{wrapfig}
\usepackage{tikz}
\usepackage{subcaption}

\newcommand{\sdgym}{\texttt{SDGym}\xspace}
\newcommand{\sd}{synthetic data \xspace}
\newcommand{\grm}{\texttt{GRM}\xspace}
\newcommand{\grms}{\texttt{GRMs}\xspace}
\newcommand{\onpr}{\texttt{on-prem}\xspace}

\newcommand{\gc}{\texttt{GaussianCopula}\xspace}
\newcommand{\ddpm}{\texttt{TabDDPM}\xspace}
\newcommand{\bt}{\texttt{Bootstrap}\xspace}
\newcommand{\ctg}{\texttt{CTGAN}\xspace}

\newcommand{\dd}{\texttt{NeMo DataDesigner}\xspace}
\newcommand{\seg}{\texttt{Segment}\xspace}
\newcommand{\rtab}{\texttt{RealTabFormer}\xspace}
\newcommand{\xgc}{\texttt{XGC}\xspace}
\newcommand{\tva}{\texttt{TVAE}\xspace}
\newcommand{\cddpm}{\texttt{ClavaDDPM}\xspace}
\newcommand{\mt}{{\grm method}\xspace}
\newcommand{\synthesizer}{synthesizer\xspace}

\definecolor{DataCeboTeal}{HTML}{00A6A6}

\hypersetup{
    colorlinks=true,
    citecolor=DataCeboTeal,
    linkcolor=DataCeboTeal,
    urlcolor=DataCeboTeal
}

\usepackage{xcolor}
\usepackage[most]{tcolorbox}
\usepackage{graphicx}

\definecolor{DataCeboAbstract}{HTML}{EAF6F5}
\definecolor{DataCeboNavy}{HTML}{101F40}

\newtcolorbox{dataceboabstract}{
    enhanced,
    colback=DataCeboAbstract,
    colframe=DataCeboAbstract,
    boxrule=0pt,
    arc=10pt,
    left=14pt,
    right=14pt,
    top=14pt,
    bottom=14pt,
    before skip=12pt,
    after skip=12pt
}

\title{\fontsize{28}{32}\selectfont SDG{\fontsize{21}{25}\selectfont YM}}

\shorttitle{%
    \fontsize{15}{19}\selectfont\color{DCNavy}%
    Benchmarking generative relational models for synthetic data generation%
}

\author{DataCebo Team\footnote{Please cite the author as ``DataCebo (2026)''. See Section~\ref{sec:authors} (Authors) for the list of contributors}\footnote{Corresponding email: kalyan@datacebo.com}}

\reporturl{https://github.com/sdv-dev/SDGym}

\reportdate{December 2026}

\reportnote{}

\reportabstract{\sdgym benchmarks generative relational models (\grms{}) across datasets on two measures: synthetic data quality and runtime. It asks a practical question: How much better is the synthetic data when we spend more on compute? To win on a dataset, a technique must produce higher-quality synthetic data than \gc, a baseline with roots in the 1960s. It must also run faster or produce higher-quality data than each competing technique. These criteria help enterprises shortlist techniques worth evaluating. To our surprise, a \mt{} based on \gc itself remains competitive on quality and runtime across many datasets.
}

\begin{document}
\renewcommand{\thefootnote}{\fnsymbol{footnote}}
\maketitle
\setcounter{footnote}{0}
\renewcommand{\thefootnote}{\arabic{footnote}}
\noindent
\begin{minipage}{\linewidth}
  \centering
  \includegraphics[
    width=\linewidth,
    height=0.41\textheight,
    keepaspectratio
  ]{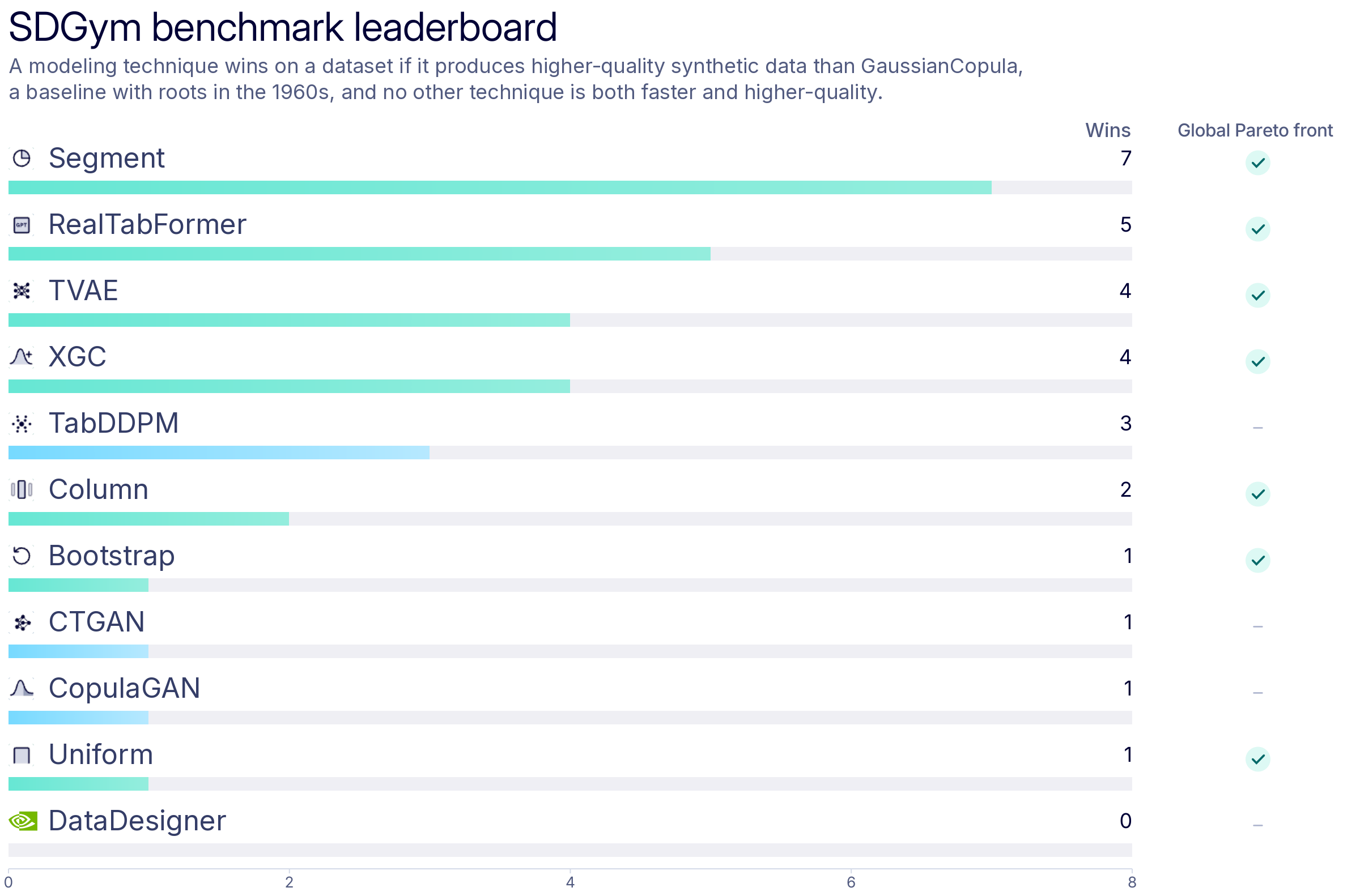}\par
  \captionof{figure}{SDGym benchmark results. Bars show the number of
    datasets on which the model trained with each \mt wins. For a model to win on a dataset, \textit{first} it must beat \gc (a method with foundations dating back to the 1960s); \textit{second}  it must either run faster or produce higher-quality synthetic data than each competing technique. Checkmarks indicate membership on the global Pareto frontier constructed across datasets. Users can eliminate \mt that are not on the frontier, and select among those remaining by examining the trade-offs on pareto frontier.}
  \label{fig:sdgym-leaderboard}
\end{minipage}
\par

\clearpage
\section*{Key takeaways}
  Runtime and costs are central to assessing whether AI techniques should be used for a task. Synthetic data generation is no exception. We created \sdgym to assess synthetic data generators created by training Generative Relational Models (\grm{s}). We evaluate a \mt in two ways: \textit{first}, a model must beat a 1960s technique, known as \gc, by producing higher quality synthetic data, \textit{second}, it must either run faster or produce higher-quality synthetic data than each competing technique. 
  Our benchmark covers a range of classical statistical techniques to deep learning based techniques. We share results and key takeaways from the longest running benchmark of synthetic data generators spanning about 15 months. 
\begin{itemize}
  \item \textbf{A statistical method from the 1960s, \gc, continues to be one of the best performers in both quality and runtime.} In our leaderboard, \seg, \xgc and \bt are all based on \gc. Many deep learning, transformer and diffusion based methods still cannot satisfy the criteria for a win. For example, \ddpm, a diffusion based method, lost to \gc on 5 out of 9 datasets. Ultimately it only won on 3 datasets. 
  
  \item \textbf{Deep learning based methods can cost as much as 367x and win on fewer datasets.}  In the single-table benchmark, \seg won on seven datasets at a cost of \$0.70 per run \footnote{A run consists of training a model on each of the 9 datasets and sampling synthetic data from each trained model.}, \ddpm on three at \$257 per run, and \rtab on five at more than \$100 per run. For a run involving 12 \mt{s}, 5 deep learning methods accounted for 99.53\% of the total compute cost. 

\item \textbf{NVIDIA’s \dd recorded 0 wins.} \dd is a general-purpose framework for multimodal synthetic data generation. Its synthetic data quality scores were comparable to those of the lowest-performing methods on the single-table datasets evaluated in common. The version of \dd we tested does not support multi-table synthesis. 

\item \textbf{Publicly available multi-table \mt{s} are not well tested to be enterprise ready.} Incorporating a \mt, \cddpm, published at top AI conference (\texttt{NeurIPS 2024}) presented us some challenges due to some assumptions it makes (we detail in Section~\ref{sec:production-quality}). It did not run on 49 of our multi-table datasets. Additionally it turned out to be the most expensive modeling technique to run on our datasets.  

  \item \textbf{To evaluate enterprise readiness, reliability has to be measured over time.}
To assess the enterprise readiness and reliability of a data generator, we recommend running the benchmarks monthly. These runs allow us to add newer methods (and retire some) and add newer, more challenging datasets. Most importantly, they reveal how these generators hold up as software dependencies change and vulnerabilities emerge. Our own runs over the course of the year revealed changes in the performance of different methods, which required us to either update their integrations into the benchmark or simply remove them from the benchmark.  

  \item \textbf{Test the capabilities your application needs.}
  Benchmarks, at best, evaluate these synthetic data generators using generalizable metrics that are independent of the downstream use case. After narrowing the list, it is paramount to assess the methods against domain-specific needs. For example, in software testing, it is important to check whether a \mt can generate unseen edge cases, produce intentionally invalid inputs, and learn from a small subset of production data.
\end{itemize}

\clearpage
\begingroup
  \setlength{\parskip}{0pt}
  \tableofcontents
\endgroup



\newpage
\section{Introduction}
\label{sec:intro}


Generative modeling of language, videos, images, audio, software, and design has had an enormous impact on society and resulted in massive productivity gains for individuals, organizations, and whole societies \citep{openai2023gpt4,openai2024gpt4o,openai2023dalle3,openai2024sora,borsos2022audiolm,noy2023productivity,brynjolfsson2025generative}. Application layers built on top of generative models enable further capabilities including reasoning, summarization, and content creation \citep{wei2022chain,lewis2020rag,yao2023react,schick2023toolformer}.

\begin{wrapfigure}{r}{0.44\textwidth}
    \centering
    \vspace{-5pt}
    \includegraphics[
        width=0.42\textwidth
    ]{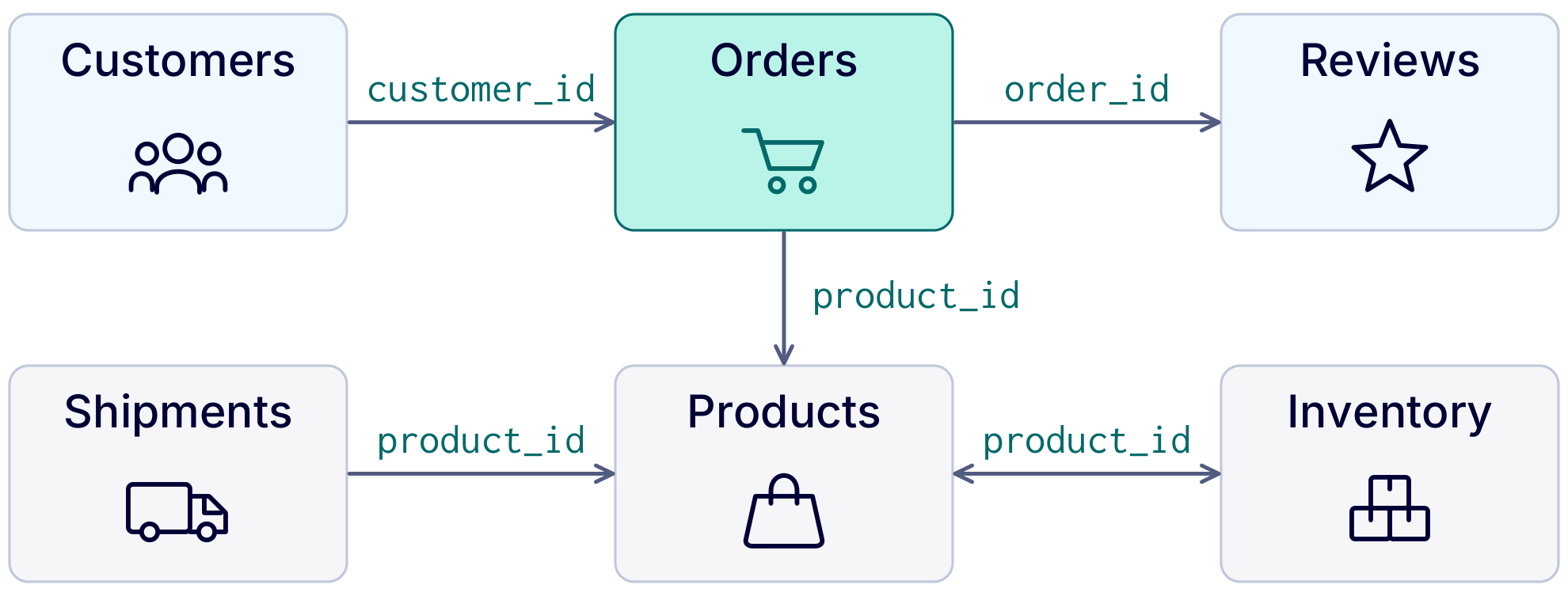}
    \caption{Example of an enterprise relational database with interconnected tables.}
    \label{fig:enterprise_relational}
    \vspace{-5pt}
\end{wrapfigure}

AI researchers have been developing similar generative methods for structured data -- the format in which most enterprise data is stored -- for more than a decade \citep{patki2016sdv,solatorio2023realtabformer,cai2023privlava,pang2024clavaddpm,ketata2025grdm,alim2026relational}. Structured data usually takes the form of a relational database \citep{codd1970relational} (or else it can be mapped to a relational database). For example, a typical consumer products company might store its data in the form of several data tables that are connected through various \texttt{IDs}, including a ``customers'' table, an ``orders'' table, a ``reviews'' table, a reference table that lists all the products the company sells, and so on, as shown in Figure~\ref{fig:enterprise_relational}. 

Generative models for this type of data are called generative relational models (\grms), because they capture relationships between columns of data within a table and across multiple tables. These relationships can be statistical, relational (\texttt{primary key, foreign key, composite keys, polymorphic relationships}), or deterministic (\texttt{rule-based}). \citep{patki2016sdv}\footnote{Relational databases also capture some of these relationships, which leads to the shared name.} 
These generative models \citep{patki2016sdv} fundamentally differ from those made for other data modalities (such as language and vision) in several ways, including what training data is used, where the training occurs, what artifact is transferable, and the relevant use cases and application layers. We highlight these differences in Table~\ref{tab:grm_comparison}. 

For structured enterprise data, training software is the transferable artifact.\footnote{In contrast, users of language models either interact with open-weight models or access proprietary models through APIs.} This software packages each GRM method as a synthesizer. Table~\ref{tab:definitions} fixes the four terms we use in the rest of the paper. Enterprises download this software and use it to train their models \onpr \citep{datacebo2026grm,sdv2026docs}. Various \grm{} training softwares and related products have been published by commercial, open-source, and academic initiatives \citep{patki2016sdv,xu2019ctgan,qian2023synthcity}.\footnote{It is noteworthy that some companies previously released commercial \grm products that were positioned more like typical software-as-a-service offerings. This was not well-received by the market, because enterprises don't want to share their proprietary business and operational data with such a service. Most of these products are no longer offered, and the companies instead now provide a software development kit (\texttt{SDK}).}

To enable comparison between techniques (and to buttress claims of superiority), creators of these \mt will benchmark them, evaluating different algorithms on the same set of problems or datasets. Benchmarks have existed since the early days of machine learning and AI, and are common in other domains, such as data management (e.g., TPC benchmarks) \citep{tpc1992tpcc}. They are often initiated by universities or standards bodies, which involve academic researchers to establish neutrality \citep{russakovsky2015imagenet}. However, with the rise of open-source software and widespread access to compute, benchmarking code and evaluation datasets can now be inspected publicly and debated in open forums; housing these systems in neutral institutions is thus less compelling\citep{pineau2021reproducibility}. Regardless of their origins, benchmarks have several limitations that make them \textit{imperfect} proxies for assessing enterprise value \citep{dehghani2021benchmark,raji2021everything,recht2019imagenet}. Here are some ways in which they fall short. 

\noindent \textbf{Runtime and computational costs are almost never mentioned.} Most benchmarks do not report runtime. In enterprise settings, this is a key factor in decision-making. Several use cases can be supported by cheaper and faster methods. Thus, the trade-off must be presented in the benchmark.

\noindent \textbf{Most benchmarks are point-in-time evaluations.} Currently, most benchmarks are performed either for academic publishing (where conferences require new methods to be compared to state-of-the-art ones) or for product comparison articles (in which vendors benchmark their proprietary products against others). As a result, they are generally point-in-time, designed for just one publication or article. Such evaluations can quickly become out of date as new \mt{s}, new datasets, and (most importantly) new requirements emerge. 

\noindent \textbf{Evaluation metrics are not aligned with downstream tasks.} Even setting aside their point-in-time nature, we find that most benchmarks are misaligned with how these models are used and the outcomes they are meant to produce in enterprise settings. In Section~\ref{sect:metrics}, we describe the factors underlying this conclusion. We argue that, at their best, these benchmarks can indicate that a software system and its models are \textit{enterprise-ready}: that they are worth investigating for possible adoption. But we find that many such evaluations fall short of assessing critical aspects of enterprise readiness.

\begin{table}[!t]
\centering
\caption{Comparison of generative models for language
and enterprise relational data.}
\label{tab:grm_comparison}
\small
\renewcommand{\arraystretch}{1.25}

\begin{tabularx}{\linewidth}{
    >{\raggedright\arraybackslash}p{0.23\linewidth}
    >{\raggedright\arraybackslash}X
    >{\raggedright\arraybackslash}X
}
\toprule
\textbf{Dimension} &
\textbf{Language models} &
\textbf{Generative relational models} \\
\midrule

Data &
Text and code &
Relational databases \\

Model class &
\texttt{LLM} &
\texttt{GRM} \\

Training data &
Primarily public and licensed corpora &
Proprietary enterprise data \\

Who trains the model? &
Typically model providers &
Enterprise using modeling software \\

Example trained model &
\texttt{GPT}, \texttt{Claude}, \texttt{Llama} &
Enterprise-specific \texttt{GRM} \\

Transferable artifact &
Pretrained model weights or API access &
Software and modeling techniques \\

Where training happens &
Primarily provider infrastructure &
Enterprise infrastructure \onpr{} \\

Model training software &
Proprietary closed-source software &
Mix of open source and commercial software \\

Applications &
Search, coding, writing, agents &
Synthetic data, testing, analytics, ML, predictions \\

\bottomrule
\end{tabularx}
\end{table}

  



\begin{table}[t!]
    \centering
    \caption{Terminology used in this paper.}
    \label{tab:definitions}
    \begin{tabular}{lp{10cm}}
    \toprule
        Term    &   Definition \\
    \midrule
        Generative Relational Model (\grm) & A class of models that learn the structure and statistical patterns of relational data and can generate synthetic relational data. \\
        \mt                                & A method that defines the architecture, training, and sampling algorithms for a generative relational model. \\
        Model                             & The trained model produced by applying a \mt to a dataset. \\
        Synthesizer                       & A software object that implements a \mt. It trains a \grm, stores its learned parameters, and samples from it. A fitted synthesizer can be saved and reloaded. \\
    \bottomrule
    \end{tabular}
\end{table}

\noindent \textbf{Systems are not transparent.} The software for many benchmarking systems has not been publicly released, which makes it difficult to assess the veracity of their claims. Answer engine optimization has led to a further slew of benchmarks, published so that AI engines can reflect them in their answers. These are largely produced by third parties and are not scientifically rigorous or transparent, and they may present higher-level capability assessments for various metrics (e.g. quality, efficacy, privacy and system requirements) that reflect vendors' self-assessments \footnote{A quick Google search for ``\texttt{Top synthetic data tools or platforms}'' turns up several comparisons that summarize vendor claims without showing how the platforms were independently tested or compared.}. Open benchmarking is therefore even more essential:  open source or source-available software lets anyone independently verify claims, at least for public methods, datasets and metrics.\footnote{To be clear, we do not consider something to be open source just because its source code is available. While the intention is there, unmaintained software generally must be updated before a benchmark can be reliably run, which takes time and effort.}

\noindent \textbf{We present our benchmarking system \sdgym and share its primary motivations.} In this paper, we introduce \sdgym{}, the first ever continuously-running benchmarking system for \grms{} as synthetic data generators. \sdgym{} is cloud-agnostic and extensible, and so can readily evaluate new \mt (and software) and incorporate new datasets. We run the benchmark every month and publish the results publicly, and maintain an openly available public source library that can be forked and run. 

We recognize the irony of arguing against benchmarking systems while presenting our own. We originally built this system for internal use, as a large-scale integration test for our algorithms. It included both the publicly available \mt{s} and commercial \mt{s} available in our product, the Synthetic Data Vault (SDV). We realized we could adapt it to address broader metrics that cannot be captured by more generic benchmarking systems, including those related to day-to-day enterprise realities, ease of adoption, and outcomes. Our aim with \sdgym{} is to test our algorithms and others on the most interesting datasets at scale, and to add further measures of enterprise readiness to the system.  


In this paper, we share what we have learned from building and working with our benchmarking system. We also provide a guide to using \sdgym{} to evaluate software and other products. In Section~\ref{sect:decision}, we highlight helpful indicators for enterprise readiness---metrics that evaluate whether a product or software will integrate effectively into enterprise settings and/or generate value. 

\section{Current state of the art of \grm{} benchmarking for synthetic data generation}\label{sect:metrics}

\begin{figure}[t!]
    \centering
    \includegraphics[width=\linewidth]{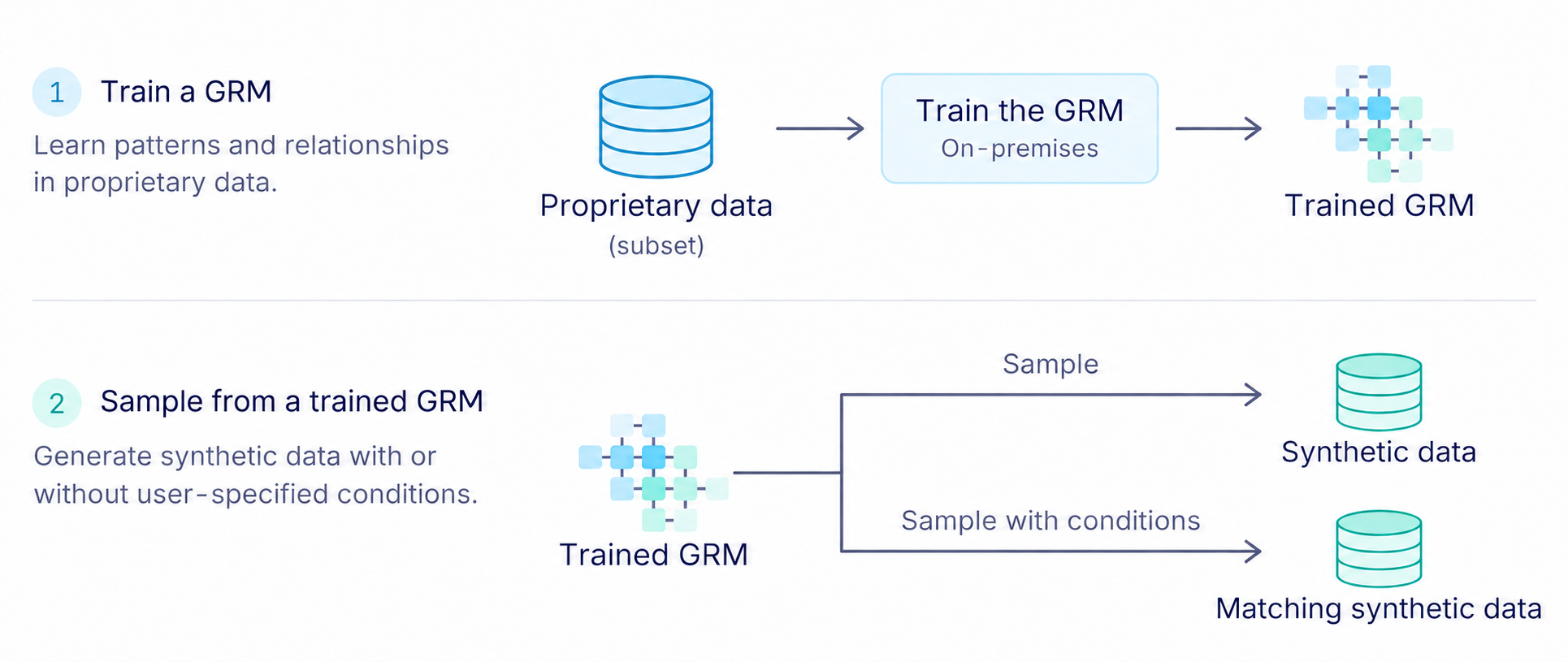}
    \caption{\small In first step one trains a generative relational model (\grm{}) method and obtains a model. This model can be saved and exported to different environments. In a separate environment synthetic data can be sampled from the trained \grm.}
    \label{fig:sd}
\end{figure}

One of the most important outputs produced by \grms{} trained on enterprise data is \sd{} \citep{patki2016sdv}. A \grm{} is trained on an enterprise's proprietary databases \onpr{}, and the trained \grm{} is then used to generate synthetic data (Figure~\ref{fig:sd}). The resulting \sd{} usually follows the statistical distribution of the real data, and the \grm{}'s conditional sampling feature allows for sampling of data that follows the same conditional distribution when some variables are fixed~\citep{xu2019ctgan}. Enterprises can safely share synthetic data~\citep{jordon2022syntheticdatawhat} with software developers, data scientists, and analysts, removing data access bottlenecks. Synthetic data is used this way in finance \citep{assefa2020synthetic},  medicine \citep{yoon2023ehrsafe}, and economics \citep{kinney2011synthetic,koenecke2020synthetic}, where data sharing is often restricted.



\noindent \textbf{Benchmarking scope for \grms{} is limited to their synthetic data generation capabilities.} Synthetic data generation has become the centerpiece of \grm evaluations~\citep{alim2026relational, qian2023synthcity} because this capability is generalizable and corresponds with a practical use case. This benchmarking can also be done solely with \grm outputs, without the need for additional harnesses or infrastructure. Thus, many evaluations do not yet measure \grms{}' ability to perform analytics, create simulations, or even enhance the training of machine learning or AI models. For example, testing a \grm's analytical capabilities---its ability to handle complex analytical queries~\citep{thirumuruganathan2020aqp} and thus effectively replace a database---requires setting up a database, compiling a set of queries, developing algorithms and metrics to evaluate the resulting estimates. Notably, these metrics may not correlate directly with synthetic data quality, and thus need their own task-specific benchmarking systems. Many task-specific benchmarking systems already exist for language, vision, and multimodal generative models, testing their ability to perform tasks including software engineering~\citep{jimenez2024swebench, wang2018gluebench, recht2019imagenet, yue2024mmmu}, and \grms{} will be no different. With that context, let us consider current state-of-the-art methods for benchmarking \grms{} for synthetic data generation.

\subsection{Standard quality metrics do not measure application-specific requirements}\label{sec:appmetrics}
Certain synthetic data generation capabilities are not measured by standard data statistical quality metrics, such as a Kolmogorov–Smirnov test~\citep{massey1951kolmogorov} or a Correlation test~\citep{spearman1904proof}, even when they are important to users. Consider a concrete example: provisioning synthetic data in lower environments to enable end-to-end software application testing. Deploying \grms{} in this scenario, we've learned that users find certain things especially valuable, shown in Table~\ref{tab:synthetic-data-testing-needs}: the ability to sample edge cases that are absent from the training data (and indeed may not have happened yet), the ability to create negative cases (data points that are not possible within a given system--for instance, users that fall below an application's minimum age, even though the training data contains no such customers), and the ability to train a \grm on a small subset of production data. Current quality-based metrics do not explicitly measure any of these capabilities, and higher synthetic data quality does not necessarily mean that a model will meet these requirements. 
\begin{table}[htbp]
  \centering
  \caption{What software testing teams need from synthetic data.
    Standard statistical quality metrics do not directly measure
    whether a synthesizer can meet these needs.}
  \label{tab:synthetic-data-testing-needs}
  \small
  \begin{tabular}{@{}
    >{\raggedright\arraybackslash}p{0.25\linewidth}
    >{\raggedright\arraybackslash}p{0.69\linewidth}
    @{}}
    \toprule
    \textbf{Testing need} & \textbf{What the synthetic data must provide} \\
    \midrule
    Unseen edge cases &
    Valid scenarios absent from the training data, including
    cases that may never have occurred in production. \\
    \addlinespace
    Negative test cases &
    Inputs that deliberately violate application rules, such as
    an applicant under 18 in an insurance system that only
    accepts adults. \\
    \addlinespace
    Limited training data &
    Usable test data from a model trained on a small subset
    of production records. \\
    \bottomrule
  \end{tabular}
\end{table}

\subsection{Benchmarks give too little weight to enterprise readiness}\label{sec:enter-ready}

\begin{itemize}
\item \textbf{Performance is not considered up front.} 
Most evaluations focus on statistical quality and rarely report the time required to achieve marginal improvements. For instance, Algorithm A may outperform Algorithm B by 0.01 on a given metric, but take 10 days, while Algorithm B produces its result in one minute. In enterprise settings, where time translates directly to cost, this gap can immediately limit adoption. Other practical constraints are similarly overlooked, including compute infrastructure requirements and costs. 

\item \textbf{Evaluations assume ideal integration conditions.} Integrating a synthetic data generator into an enterprise workflow often introduces challenges. The ability of a generator to handle these challenges is not evaluated by a typical benchmark. For instance, data lineage is often incomplete or unavailable in enterprise datasets; without it, foreign key relationships are not clearly defined, even though many benchmarks assume they are. Similarly, metadata---typically assumed to be present in benchmark settings---is often missing or inconsistent in real environments. Additionally, integrating a synthetic data generator with an enterprise database requires a level of data understanding that either a user has to provide or the \mt{} should self discover. For example, consider presence of a look up table. In most scenarios it is not necessary to model this table. Benchmarking systems assume such tables are not present and when they are, the benchmarking can lead to misleading conclusions \footnote{In a vendor comparison, \citet{iyer2024multitable} reported that SDV's
\texttt{HMASynthesizer} had still not completed its run on a credit card
dataset after more than three hours. In our cookbook, we kept the
\texttt{district} lookup table as-is and treated district IDs as categorical
variables. HMA trained on the remaining seven tables in about 23 minutes
and generated a full-size synthetic dataset in another 15 minutes
\citep{datacebo2026hma}.}. Connecting a synthetic data generator to this heterogeneous landscape requires a translation layer. If that layer is at all inaccurate, the system may fail to reproduce the performance suggested by benchmarks. 



\item \textbf{Benchmark gains are difficult to translate into enterprise value.} When benchmarking results are presented, even clear “improvements” are difficult for most readers to translate into real-world impact. Most benchmarking systems rely on highly sophisticated statistical metrics, and the presence of marginal gains---sometimes expressed as small percentage increases---offers little insight into whether those differences are meaningful in practice. New metrics often highlight incremental distinctions without clarifying their practical significance.\footnote{This pattern persists even in more mature areas, such as classical predictive machine learning, where decades of research have already shown that benchmark
performance often fails to translate into enterprise outcomes
\citep{hand2006illusion,wagstaff2012matters}. Recent benchmarking efforts have gone a step further by introducing comparison schemes such as Elo-style rankings, which rank algorithms relative to one another rather than against an absolute metric \citep{hayler2026relarena}. While novel, such approaches can add another layer of abstraction and make results even harder to interpret.} The disconnect between marginal metric improvements and enterprise KPIs, combined with increasingly opaque evaluation methods, suggests that benchmarks often signal progress without necessarily delivering meaningful value for enterprises.


\end{itemize}

\subsection{Datasets or problems are skewed}\label{sec:datasets}
Benchmarks rely on publicly available datasets, such as those in the UCI dataset repository~\citep{kelly2023uci}. Many of these datasets are highly curated and clean. They are not representative of the databases found in real-world enterprise settings, which are generally messy, incomplete, and not as nicely shaped as publicly available ones~\citep{vogelsgesang2018getreal, vanrenen2024tpc, ding2021retiringadult}. Real databases also have unique characteristics: They may be very big, very small, or very wide; have many categorical columns with very high cardinality; and so on. For example, the commonly used datasets for benchmarking synthetic data generation, \texttt{Adult} and \texttt{census}, do not resemble any of the real-world enterprise datasets we have encountered. Even when enterprises venture to release datasets, they clean, curate, and most importantly subset them, rather than releasing them in the form in which they would actually be encountered.

\section{How to use benchmarks as a decision guide}\label{sect:decision}
At this point, it would be reasonable to ask: \textbf{what are benchmarks useful for?} Despite the concerns raised above, we still developed a benchmarking system, \sdgym, and have run it every month for more than a year. We realized that, while benchmarks cannot guarantee how well generators will work for enterprise, they can help enterprises discard unfit options, learn useful trade-offs, and save significant product and engineering effort---if, instead of giving one best model, they provide a subset of carefully curated approaches that are enterprise-ready. 


\subsection{Enterprise readiness assessments for synthetic data generators}
Enterprises contend with a crowded landscape of choices; for companies like ours, that abundance is competition. Benchmarks are a practical way to quickly narrow the field. Although benchmark results are imperfect measures of enterprise adoptability, as discussed in sections ~\ref{sec:appmetrics}, ~\ref{sec:enter-ready}, and ~\ref{sec:datasets}, we have chosen a suite of tests that together set minimal acceptance criteria. Because we evaluate across multiple axes---coverage, runtime performance, and accuracy---and ground those evaluations in a deep understanding of enterprise workflows, we can rapidly assess a competing approach, independent of media hype. For us, this creates focus.

Here are the tests that make up our suite:



\noindent \textbf{Continuous reliability test.}
Reliability tests check whether a software system is actively maintained, stable, and compatible with evolving dependencies. Systems can fail reliability tests for a number of reasons, including reliance on outdated Python versions, inability to work with newer requirements, and broken functionalities. We detail some of these challenges in Section~\ref{sec:production-quality}. We run our benchmarking system on a continuous monthly cadence to ensure that all evaluated synthesizers pass this test and remain dependable over time. This allows us to incorporate new datasets and assess \mt{s} against increasingly comprehensive benchmark suites. Without this ongoing validation, neither software nor the synthetic data it produces can be considered reliable. 

\noindent \textbf{Time-to-result test.}
To be enterprise-ready, a synthetic data generator must produce results reliably and within a bounded time. To enforce this, our benchmark applies a fixed timeout for each dataset-synthesizer combination (typically four days).
If a synthesizer fails to produce results within this window, its output for that dataset defaults to a uniform synthesizer baseline (for both single-table and multi-table settings). This reflects a core enterprise requirement: a system must always produce a usable output (even if it is a minimal fallback) rather than fail silently or indefinitely.

\noindent \textbf{Global pareto efficiency test.}
We evaluate synthetic data generators on two competing objectives: quality (the average data quality across datasets) and performance (the log₁₀ of aggregate runtime).
These dimensions define a Pareto frontier (shown in Figure~\ref{fig:single-table-pareto}). A generator lies on the frontier only if no other generator outperforms it on both axes simultaneously. This ensures that models are evaluated based on trade-offs between quality and efficiency, rather than on a single metric.  

\noindent \textbf{1960s test.}
A synthesizer is considered a winner for a dataset only if it satisfies two conditions. First, it must lie on the Pareto frontier, meaning no other synthesizer is both higher quality and faster. Second, it must match or exceed the quality of a reliable baseline: the Gaussian copula synthesizer, based on a well-established generative technique introduced in the 1960s~\citep{sklar1959copula}~\footnote{Copulas were introduced in 1959~\citep{sklar1959copula}, and became popular in the 1960s.}. Any synthesizer that fails to outperform this baseline is excluded. This ensures that winners are not only Pareto-optimal, but also meaningfully better than a proven, computationally efficient standard.

\subsection{How to use \sdgym to guide decisions within enterprise}\label{sec:dec-guide}
An enterprise can use \sdgym as a decision guide under multiple scenarios. We present these scenarios below. \sdgym is publicly available and we maintain it continuously.

\begin{itemize}
\item \textbf{Shortlist generators using \sdgym{s} published results.} If enterprises do not want to run their own benchmark, they can use \sdgym{s} latest leaderboard as a decision guide. They can ask: what is the win count for the \mt? Then pick the top \textit{k} methods and use the global Pareto curve to assess quality-efficiency trade-offs. Any methods that are not on the global pareto front can be deprioritized. 
\item \textbf{Assess a vendor during proof-of-concept (POC) using \sdgym.}  This is the most likely situation that enterprises will find themselves in when they are planning a POC with a vendor before adopting its synthetic data technology. In this situation, an enterprise can clone the \sdgym library, request that the vendor incorporate its proprietary \mt using the functionality provided by \sdgym to incorporate a custom synthesizer (see Section~\ref{add}), and benchmark the method to see if it successfully passes the tests and is on the global Pareto front. An enterprise can continue to update and run \sdgym from then on, even after purchasing the technology, since \sdgym may add new \mt{s} and datasets over time. This will ensure that an enterprise has state-of-the-art technology.

\item \textbf{Benchmark in-house generators using \sdgym.} Similar to the previous situation an enterprise can set up a \sdgym internally to benchmark their internal efforts. We strongly recommend setting up an internal benchmark before development begins to establish baseline expectations for quality and runtime.
\end{itemize}

\section{Synthetic data generators} \label{sec:sdgeneration}
There are several synthetic data generators that learn the probability distribution of rows with tabular datasets, and allow sampling new rows that adhere to the same distribution. In this section, we define the problem of synthetic data generation for tabular data, and propose our abstraction of \synthesizer{s}. Moreover, we provide details on how to evaluate such \synthesizer{s}.

\subsection{Formal Definition}

Let $\mathcal{D}_{\text{real}} = \{x_i\}_{i=1}^{N}$ be a table of $N$ rows over $C$ columns. We assume rows are drawn from an unknown distribution $P_{\text{real}}$ over a
domain $\mathcal{X} = \mathcal{X}_1 \times \cdots \times \mathcal{X}_C$. Let $\mathcal{M}$ denote the metadata that describes the data and assigns each column $\mathcal{X}_j$ to a semantic data type (sdtype), such as numerical, categorical, etc. 

Then we can train a \mt $\mathcal{G}$ on the real data,
\[
\hat\theta = \mathcal{G}(\mathcal{D}_{\text{real}}),
\]
yielding a generative distribution $P_{\hat\theta}$ over $\mathcal{X}$, from which synthetic data are sampled:
\[
\mathcal{D}_{\text{synth}} = \{\tilde{x}_i\}_{i=1}^{\tilde N},
\qquad \tilde{x}_i \sim P_{\hat\theta},
\]
where $\tilde N$ need not equal $N$.

A relational dataset $\mathbf{D} = (\mathcal{D}^{(1)}, \ldots, \mathcal{D}^{(L)})$ consists
of $L$ tables, each with its own columns and domain $\mathcal{X}^{(\ell)}$. Tables are linked by a set of relationships $\mathcal{R}$, where each relationship is described as a tuple $(p, j_p, q, j_q) \in \mathcal{R}$, which states that column $j_q$ of child table $q$ is a foreign key referencing primary-key column $j_p$ of parent table $p$. Each relationship imposes referential integrity:
\[
\{x_{j_q} : x \in \mathcal{D}^{(q)}\}
\subseteq \{x_{j_p} : x \in \mathcal{D}^{(p)}\}.
\]
The metadata $\mathcal{M}$ records per-table sdtypes, primary keys, and $\mathcal{R}$,
which together define a directed graph over the tables. Rows are no longer independent
across tables, so the target is a distribution over entire databases,
$P_{\text{real}}(\mathbf{D})$, including the number of child rows per parent row.
Synthetic databases $\mathbf{D}_{\text{synth}}$ must also satisfy referential integrity.

For ease of notation, in the remainder of this paper we use $\mathcal{D}$ to denote
a dataset of either modality, whether a single table $\mathcal{D}$ or a multi-table
dataset $\mathbf{D}$.

\subsection{Generative Relational Models and Synthesizers}
Most algorithms require a set of pre-processing steps to numerically encoded columns, transform dates, introduce noise, etc. A generative relational model (\grm), takes the data $\mathcal{D}_\text{real}$ in its raw format alongside its metadata $\mathcal{M}$ to learn the distribution and generate the synthetic data $\mathcal{D}_\text{synth}$.

We define an \sdgym \textit{synthesizer} $\mathcal{S}$ as a software object of a \grm together with everything it needs to consume real data and to return synthetic data in a standardized form.

\noindent\textbf{Standardized input.}
The input is always the pair $(\mathcal{D}_{\text{real}}, \mathcal{M})$. The data is passed in its original domain $\mathcal{X}$, without any encoding, scaling or imputation, and the metadata is the only description of the data that the synthesizer receives. Any pre-processing that $\mathcal{G}$ requires is part of the synthesizer. Typically, $\mathcal{S}_{\text{fit}}$ uses $\mathcal{M}$ to build a set of reversible transformation $T_{\mathcal{M}}$ to transform the input into the representation expected by $\mathcal{G}$, and fits $\mathcal{G}$ on the transformed data.

\noindent\textbf{Standardized output.}
The output always lies in the same domain as the input: $\mathcal{D}_{\text{synth}}$ has the same $C$ columns as $\mathcal{D}_{\text{real}}$, and every value of column $j$ belongs to $\mathcal{X}_j$. Any post-processing is part of the synthesizer: $\mathcal{S}_{\text{sample}}$ applies $T_{\mathcal{M}}^{-1}$ to the samples of $\mathcal{G}$. As a result, $\mathcal{D}_{\text{real}}$ and $\mathcal{D}_{\text{synth}}$ can be compared column by column, and the same evaluation applies to every synthesizer.

\noindent\textbf{Interface.}
A synthesizer must define a pair of operations $\mathcal{S} = (\mathcal{S}_{\text{fit}}, \mathcal{S}_{\text{sample}})$ with fixed signatures:
\begin{align*}
\mathcal{S}_{\text{fit}} &: (\mathcal{D}_{\text{real}}, \mathcal{M}) \mapsto \hat\theta \\
\mathcal{S}_{\text{sample}} &: (\hat\theta, \tilde N) \mapsto \mathcal{D}_{\text{synth}}
\end{align*}
$\mathcal{S}_{\text{fit}}$ receives the real data and its metadata and returns the learned parameters $\hat\theta$. $\mathcal{S}_{\text{sample}}$ receives $\hat\theta$ and the number of rows to generate, and returns $\tilde N$ synthetic rows drawn from $P_{\hat\theta}$.

The benchmark interacts with a synthesizer only through these two operations. Three properties follow: (1) any generative algorithm can be benchmarked, whatever its library or model family, by wrapping it in the two operations; (2) training and sampling are separate calls, so the time and memory of each are measured separately; (3) since inputs and outputs share one form, every synthesizer is run and evaluated by the same code, and differences in scores reflect the synthesizers rather than how each was called.

\subsection{Evaluation}
\sdgym evaluates synthesizers on multiple fronts, in terms of validity, quality, and privacy. In this subsection, we go through the quality report, which measures the statistical similarity between real data and synthetic data. The data validity and privacy metrics are listed in Appendix~\ref{app:metrics}.

\label{sec:quality}
The Quality Report measures the statistical similarity between the real and the synthetic data, capture statistical quality measurements between columns and across multiple tables. For single-table data it has two properties: \textit{Column Shapes} and \textit{Column Pair Trends}. For multi-table there are two additional properties: \textit{Cardinality} and \textit{Inter-table Trends}. Each property is scored between $0$ and $1$, and is the average of the scores of its components:
 
\paragraph{Column Shapes.}
This property measures how well the synthetic data reproduces the marginal distribution of each column. Based on the semantic data type of the column, the metric will employ \texttt{KSComplement} if the column is continuous or \texttt{TVComplement} if the column is discrete. Each column receives one score, and the Column Shapes score is the average over all columns.
 
\paragraph{Column Pair Trends.}
This property measures how well the synthetic data reproduces the relationship between each pair of columns in a table: the correlation between two continuous columns, or the joint distribution of two discrete columns. Each pair receives one score, and the Column Pair Trends score is the average over all pairs.
 
\paragraph{Cardinality.}
This property is only computed for multi-table datasets. For every parent-child relationship, it measures whether the synthetic data preserves the distribution of the number of children that each parent row has. The Cardinality score is the average of all available relationships.
 
\paragraph{Inter-table Trends.}
This property is only computed for multi-table datasets. It is the analogue of Column Pair Trends for pairs of columns that belong to different tables, for example a column of a parent table that is correlated with a column of its child table. The Inter-table Trends score is the average over all such pairs.

\section{SDGym: Our Benchmarking System} 
\label{sec:sdgym}
This section describes our system, \sdgym, and its core components that helped develop a sustainable benchmarking system. First, we describe its architecture and core components, followed by how to use the \sdgym system. Next, we provide guidance as to how one can supply their own synthesizer or propose a dataset to be included in the benchmark. Lastly, we detail some of the important design choices we included in \sdgym to provide robust and reliable results.

\subsection{\sdgym Architecture}
\label{sec:architecture}

\begin{figure*}[!t]
    \centering
    \includegraphics[width=0.95\linewidth]{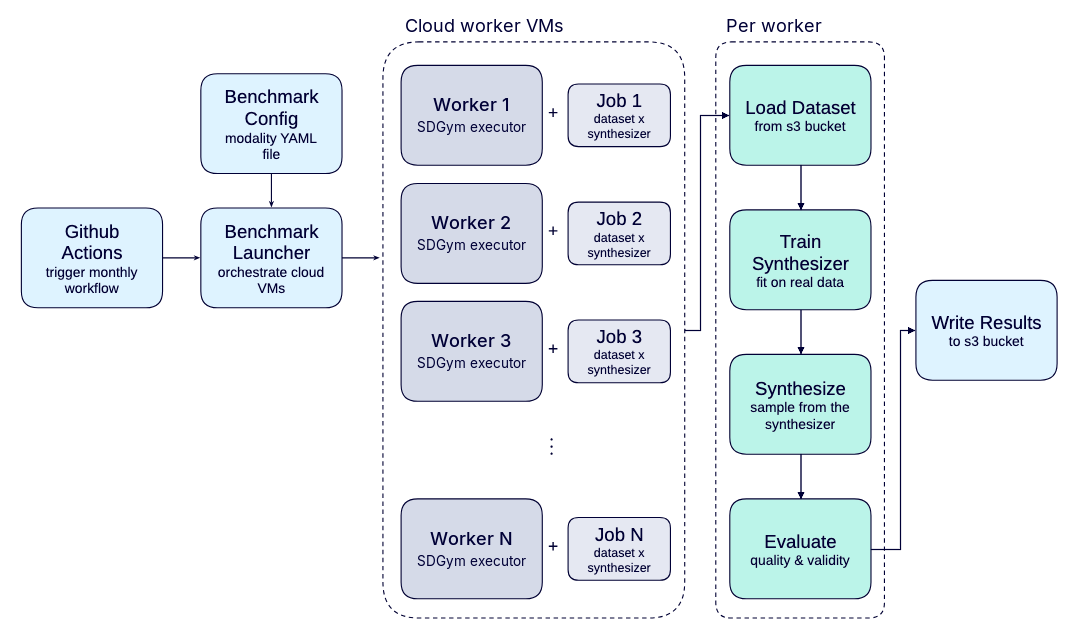}
    \caption{SDGym Architecture. \sdgym is composed of two subsystems: (1) Benchmark Launcher which orchastrates and manages cloud instances based on the given configuration; (2) Benchmark Executor which trains and samples the synthesizers on given datasets specified in the job list. Each result in the benchmark is uploaded to a S3 asynchronously.}
    \label{fig:sdgym-architecture}
\end{figure*}

\sdgym is a cloud-based fully automated benchmarking framework for \grm{s}. Its architecture, depicted in Figure~\ref{fig:sdgym-architecture}, is partitioned into two logically distinct subsystems: the orchestration subsystem \textbf{Benchmark Launcher} and the execution subsystem \textbf{Benchmark Executor}, which communicate through a declarative job specification and a shared cloud storage layer. This separation allows the two subsystems to evolve independently and enables the execution tier to scale horizontally without any coordination overhead between worker instances.

The benchmark is triggered on a monthly basis using Github actions, creating a new publicly published leaderboard that reflects the performance of the latest versions of all registered synthesizers against a given dataset corpus. The benchmark schedule also supports manual dispatch, allowing maintainers to trigger ad-hoc runs as necessary.

\subsubsection{Benchmark Launcher}
The launcher is responsible for all orchestration concerns: parsing configuration, constructing a job schedule, and provisioning cloud compute instances.

\noindent\textbf{Configuration.} The benchmark is parameterize through a two-level YAML configuration file. The first level declares the parameters that are invariant across modalities. This includes: the execution timeout (by default set to 4 days), the evaluation scores to compute (whether quality, validity, and/or privacy), and the cloud platform of choice. Currently, \sdgym supports both AWS and GCP. The second level declares the dataset corpora and the list of synthesizers to include, which is modality dependent. Later, the configuration will be used to create a list of jobs.

\noindent\textbf{Jobs.}
A single job defines the scope of work for the executor which states which synthesizer/dataset to process. The benchmark launcher takes in the declared datasets and synthesizers to dynamically construct the job list. Let there be $n_{\mathcal{S}}$ synthesizers and $n_{\mathcal{D}}$ datasets. The launcher will create a list of jobs, one for each synthesizer--dataset pair, and then split the jobs across $k$ cloud instances. The current benchmark setup has $k = n_{\mathcal{S}} \times n_{\mathcal{D}}$ to make sure an instance has only a single job.

\noindent\textbf{Cloud Management.}
Using the configuration, the benchmark launcher starts the benchmark process with \texttt{.launch()} method. The method will then spin up cloud instances and supply each with an appropriate job list. As of writing this paper, the current implementation supports Google Cloud Platform (GCP) and Amazon Web Services (AWS) EC2 for backend compute.

Each provisioned VM is supplied with a startup script that performs two operations: (1) installs the SDGym library and all optional dependencies via \texttt{pip install "sdgym[all]"}, and (2) invokes the benchmark execution command with the job-specific arguments (synthesizer names, dataset names, output destination). To view the current status of the benchmark, users can use \texttt{.get\_instance\_status()} which will show the instance ID and the status of the job.
The VMs self-terminate upon job completion or timeout, and results are written asynchronously to the shared S3 output bucket. To forcefully stop the benchmark, users can manually run \texttt{.terminate()}.

\subsubsection{Benchmark Executor}
\label{sec:executor}
The executor runs the entire process of training a synthesizer, generating synthesized samples, and evaluating the performance of the synthetic data on each provisioned instance. Each computation operates independently of the launcher once the instance is booted.

\noindent\textbf{Dataset Loading.}
The first step in the process is to load the assigned dataset from the dataset registry. \sdgym has a dedicated AWS S3 bucket that hosts these datasets for direct access. Each dataset is stored alongside its artifacts:
\begin{itemize}
    \item \texttt{data.zip}: contains a single or multiple \texttt{.csv} files depending on whether the data is single-table or multi-table.
    \item \texttt{metadata.json}: describes the schema, columns' sematic data types (sdtype), primary key, and relationships for multi-table datasets.
    \item \texttt{metainfo.yaml}: records information about the data, such as how many tables it has and its size.
\end{itemize}
Local datasets can be used instead of the S3 data registry by providing a folder path. In this situation, the launcher will copy the folder's contents to the instance in order to load the data.
The executor loads the data $\mathcal{D}$ and metadata $\mathcal{M}$ in-memory for the next step in the process.

\noindent\textbf{Training.}
Given the real dataset $\mathcal{D}_{real}$ and its respective metadata $\mathcal{M}$, the executor calls \\\texttt{get\_trained\_synthesizer($\mathcal{D}_{real}$, $\mathcal{M}$)} to first instantiate the synthesizer then train it using $\mathcal{S}_\text{fit}$ property. During the fitting process, the benchmark keeps track of the memory consumption and the time it takes to train. Both items are then included in the benchmark result.

\noindent\textbf{Synthesizing.}
After the training is complete, the executor will generate the synthetic data $\mathcal{D}_{synth}$ next. The synthetic data is sampled from the synthesizer using the universal abstraction of \\\texttt{sample\_from\_synthesizer($\mathcal{S}$, $n$)}, which internally calls $\mathcal{S}_\text{sample}$, where $n$ reflects the number of rows observed in $\mathcal{D}_{real}$. If $\mathcal{D}_{real}$ is a multi-table dataset, then the sample size will preserve proportion of tables relative to each other. In addition, the benchmark will record the sample time and add it to the benchmark result.

\noindent\textbf{Evaluating.}
The executor evaluates the quality of $\mathcal{D}_{\text{synth}}$ relative to $\mathcal{D}_{\text{real}}$ using the SDMetrics~\footnote{\url{github.com/sdv-dev/SDMetrics}} library, which compares the marginal and conditional distributions of $\mathcal{D}_{\text{synth}}$ relative to $\mathcal{D}_{\text{real}}$ across all columns and tables for multi-table datasets. In addition, it captures whether the synthetic data was successful at preserving column-pair trends and inter-table trends for multi-table datasets.

If the synthesizer errored out before the executor is able to compute a quality score, then the backup synthesizer’s score will be reported. Each adjusted score $\Tilde{S}$ is then computed as:
\[
    \Tilde{S} =
    \begin{cases}
        S & \text{if } S \geq 0 \\
        S_{\text{uniform}} & \text{otherwise}
    \end{cases}
\]
where $S$ and $S_{\text{uniform}}$ are the raw scores of synthesizer $\mathcal{S}$ and the uniform synthesizer on the same dataset, respectively. Where \texttt{Uniform} synthesizer is a simple fallback synthesizer which samples each column uniformly.

\subsection{\sdgym Usage}
\begin{figure}[t]
    \input{listings/benchmark_executor_new}
    \input{listings/benchmark_launcher_new}
\end{figure}

In this subsection, we illustrate the usage of \sdgym and how to run it locally or on the cloud.

\noindent\textbf{\sdgym locally.}
To run the benchmark, it is a single function call that takes the names of built-in synthesizers, and the names of the datasets as shown in Figure~\ref{fig:local}.
The \texttt{timeout} parameter limits the time a synthesizer may spend on training and sampling for one dataset. The function then returns a table with one row per synthesizer and dataset, which holds the training and sampling times, the peak memory, the size of the trained model, the diagnostic, and quality scores, and the error message of any job that failed. The \texttt{Uniform} synthesizer is added to every run automatically and provides the reference for the adjusted scores of Section~\ref{sec:architecture}. When an output destination is given, \sdgym also saves the artifacts of the benchmark, including: the trained synthesizer, the synthetic data and the quality report of every job in a dated folder, so that a run can be inspected later without a re-run. \texttt{benchmark\_multi\_table} offers the same interface for multi-table datasets and synthesizers.

\noindent\textbf{\sdgym on the cloud.}
Running the benchmark locally is not feasible as the number of synthesizers the complexity of datasets grows. Therefore, \sdgym provides a seamless interface to use virtual machines on the cloud for benchmarking, see Figure~\ref{fig:launcher}. A run is described by a configuration file with four parts: the modality (single-- or multi-table), the parameters passed to the benchmark function, the virtual machine to use, and a list of instance jobs. Each instance job names a set of synthesizers, a set of datasets and the S3 location where the results are written. An example config file is illustrated in Figure~\ref{fig:config-file-benchmark-launcher} in Appendix~\ref{app:config-file}. The launcher validates the configuration and starts one virtual machine on Google Cloud / AWS EC2 for each instance job, so the jobs run in parallel and a failure in one does not affect the others. Credentials for the compute and storage services are read from environment variables or from a separate credentials file, and never appear in the configuration. After the launch, \texttt{get\_job\_status} reports whether each pair of synthesizer and dataset is queued, running, completed or failed, and \texttt{terminate} stops the machines that are still running. Synthesizers are referred to by name in the configuration, so the launcher runs the synthesizers that are part of \sdgym; a new synthesizer enters the cloud benchmark once it has been added to the library. The monthly runs of Section~\ref{sec:live-app} use this same mechanism, with a configuration that contains one instance job for every pair of dataset and synthesizer.

\subsection{Adding new datasets and synthesizers}\label{add}

One of the fundamental designs of \sdgym is its ability to integrate new datasets and synthesizers. A new dataset can enter \sdgym in two ways, depending on how long it is meant to stay. A dataset that should become part of the benchmark corpus is added to the S3 registry, together with the artifacts described in Section~\ref{sec:executor}. Once it is registered, it is referred to by name like any other dataset, in the benchmark functions and in the launcher configuration, and it is included in the monthly runs of Section~\ref{sec:live-app} from then on. A custom dataset that only needs to be benchmarked once does not have to be registered. The user stores it in a local folder or in a bucket of their own, and passes that location to the benchmark function through the \texttt{additional\_datasets\_folder} parameter. 

\label{sec:new_synthesizers}
\begin{figure*}[t]
  \centering
  \footnotesize
  \begin{dcPython}[title={Custom Synthesizer Example}]
# 1. Define training function
def get_trained_synthesizer(data, metadata):
    # create an object to represent your synthesizer
    # train it using the data and metadata
    return synthesizer


# 2. Define sampling function
def sample_from_synthesizer(synthesizer, n_rows):
    # use the trained synthesizer object to sample
    # n_rows of synthetic data
    return synthetic_data


# 3. Register synthesizer
from sdgym import create_single_table_synthesizer

MyCustomSynthesizerClass = create_single_table_synthesizer(
    get_trained_synthesizer_fn=get_trained_synthesizer,
    sample_from_synthesizer_fn=sample_from_synthesizer,
    display_name='MyCustomSynthesizer'
)
  \end{dcPython}
  \caption{Custom synthesizers are defined through a training function
  and a sampling function.}
  \label{fig:custom-synthesizer}
\end{figure*}

In addition to native synthesizer, \sdgym allows you to benchmark a custom, single-- or multi-table synthesizer. We provide extensive guidance on how to add a new synthesizer in the correct format in our documentation~\footnote{\url{https://docs.sdv.dev/sdgym/customization/synthesizers/custom-synthesizers}}.

\noindent\textbf{Creating your synthesizer.}
\sdgym treats a synthesizer as a pair of functions (Figure~\ref{fig:custom-synthesizer}). The training function receives the real data $\mathcal{D}_\text{real}$ and its metadata $\mathcal{M}$, and returns an object that represents the trained synthesizer $\mathcal{S}$. The sampling function receives that object and the number of rows to generate, and returns the synthetic data $\mathcal{D}_\text{synth}$.

\texttt{create\_single\_table\_synthesizer} wraps the two functions into a synthesizer class under a display name. \texttt{create\_multi\_table\_synthesizer} follows the same pattern, except that its sampling function receives a scale factor instead of a row count. The benchmark only ever calls these two functions, so a \mt from any library can be wrapped without changing its code.


\subsection{Design Choices}
\noindent \textbf{Timeout.} Some synthesizers, particularly transformer-based \synthesizer{s} can take significantly longer to complete, while others may finish within minutes for the same dataset. To manage this variability, we enforce a configurable timeout for each job. This approach serves two purposes. First, it allows us to control overall execution time when running large combinations of datasets and synthesizers across distributed instances. Second, it provides a practical signal of production readiness: synthesizers that consistently exceed acceptable time bounds highlight limitations in performance and may not meet deployment requirements.

\noindent \textbf{Graceful degradation.} If a synthesizer times out, encounters an error, or does not support a given dataset (which is more common in multi-table scenarios), we fall back to a default synthesizer to assign its data quality score. This default synthesizer generates data using a uniform distribution, sampling each column independently both within a table and across tables. This design choice enables graceful degradation, a critical requirement in enterprise environments. Every training run is expected to produce a usable synthesizer and generate synthetic data, even if the resulting quality is lower than desired. By ensuring that a fallback mechanism is always in place, we prevent failures from disrupting the overall workflow. Additionally, this approach provides a consistent baseline for evaluation, allowing failed or unsupported runs to be included in benchmarking without blocking progress.

\noindent \textbf{Avoiding ``benchmarking debt''.} We introduce the concept of ``benchmarking debt''. When a benchmarking system is run only at a point in time and then left idle, revisiting it later often reveals two common issues. First, underlying dependencies may have evolved, requiring substantial updates to restore compatibility. Second, changes in libraries or environments may cause certain synthesizers to degrade in performance or fail altogether, necessitating additional fixes. We refer to this accumulation of required updates and fixes as \textit{``benchmarking debt''}--a form of technical debt that arises from infrequent execution of benchmarking workflows. The longer the gap between runs, the greater the accumulated effort needed to bring the system back to a reliable state. To mitigate this, we adopt a continuous benchmarking approach. The system is executed on a fixed monthly schedule, even in the absence of new datasets or synthesizers. This incremental cadence helps surface issues early, making them easier to diagnose and resolve. In addition, regular execution ensures that synthesizer performance remains consistent over time and is not adversely affected by changes in underlying dependencies. It also guarantees that the benchmarking infrastructure itself remains operational and up to date.

\section{Live Application}
\label{sec:live-app}
\begin{figure*}[t!]
  \centering
  \includegraphics[width=\textwidth]{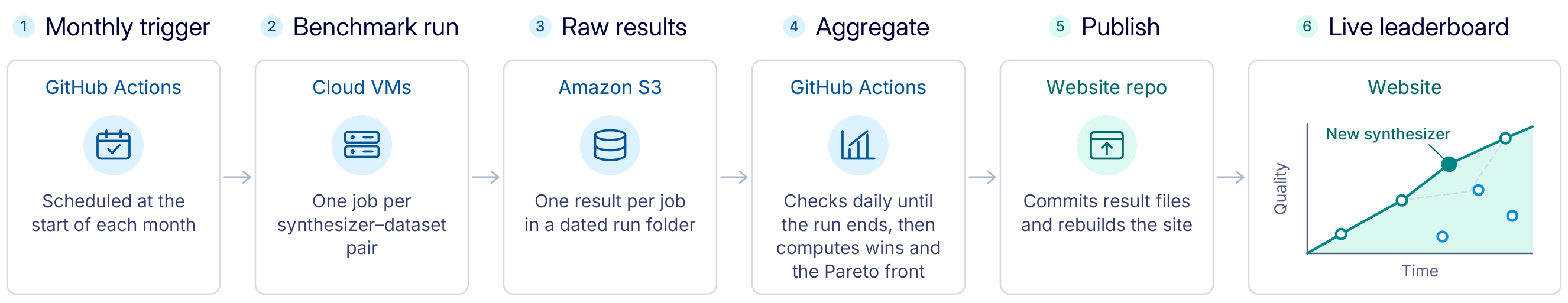}
  \caption{Live application pipeline. \textcircled{\scriptsize 1} a scheduled Github actions workflow launches the benchmark; \textcircled{\scriptsize 2} each job runs on cloud VMs; \textcircled{\scriptsize 3} which write their results to S3. \textcircled{\scriptsize 4} a second workflow waits for all jobs to finish, aggregates the results and recomputes the quality-speed Pareto front, \textcircled{\scriptsize 5} which then pushes the aggregated files to the website repository,  \textcircled{\scriptsize 6} and updates the website's leaderboard.}
  \label{fig:live-pipeline}
\end{figure*}

Most benchmarks for synthetic data generators are published once, as a table in a paper, and become stale as soon as new synthesizers are released or existing ones are updated. \sdgym instead runs as a \emph{live} benchmark: the full evaluation is re-executed every month without human intervention, and its results are published on a public leaderboard~\footnote{\url{https://datacebo.com/sdgym/}}. The entire pipeline from monthly trigger to publishing on the website is automated. Figure~\ref{fig:live-pipeline} gives an overview; the remainder of this section describes each stage.

\paragraph{Monthly runs.}
Two scheduled workflows start the benchmark, one per modality. Both single-- and multi-table benchmarks starts on the first day of each month. The current configuration produces $9 \times 12 = 108$ jobs for the single-table benchmark and $69 \times 5 = 345$ jobs for the multi-table benchmark, each on a 16-vCPU high-memory instance with one NVIDIA T4 GPU. Every run writes to its own dated folder (\texttt{SDGym\_results\_MM\_DD\_YYYY}) together with the \sdgym version that produced it, so the raw results of all past runs are kept and can be re-analysed later.

\paragraph{Collecting results.}
Collection is handled by a separate upload workflow. It is triggered when the run workflow finishes, and it also runs once a day as a poll, because the jobs keep running long after that workflow has exited. On each run it looks up the latest entry in the run index and checks whether every job has finished. If some jobs are still running and the time budget plus grace period has not passed, it exits without doing anything. Once the grace period has passed, it terminates any VMs that are still running and records their jobs as unfinished. After a successful upload it writes a marker file to the run folder. Later polls see the marker and skip the run, so each monthly run is published exactly once.

\paragraph{The live Pareto front.}
The leaderboard reports the trade-off between quality and computational time. Quality is the adjusted quality score $\tilde{S}$ of Section~\ref{sec:architecture}, and time is the total time a synthesizer $\mathcal{S}$ needs to fit and sample, with a timed-out job charged the full time budget. For each dataset, a synthesizer $\mathcal{S}$ is on the Pareto front when no other synthesizer has both higher quality score and lower time.

A synthesizer earns a \textit{win} on dataset $\mathcal{D}$ if it lies on the Pareto front and its quality is at least that of a modality-specific baseline (Gaussian copula for single-table data and multi-table data, where a Gaussian copula is used for each table independently, it's called \texttt{Independent} synthesizer). This second condition stops a synthesizer from winning just by being fast and low-quality. The leaderboard ranks synthesizers by their number of wins. It also plots an overall Pareto front, computed from each synthesizer's total time and mean quality across all datasets, as shown in Table~\ref{tab:leaderboard}.

\begin{wraptable}{r}{6.5cm}
    \centering
    \begin{tabular}{lcc}
    \toprule
         &  & On Global\\
        \mt & Wins & Pareto-Front\\
    \midrule
        Segment         & 7 & \checkmark\\
        RealTabFormer   & 5 & \checkmark\\
        TVAE            & 4 & \checkmark\\
        XGC             & 4 & \checkmark\\
        TabDDPM         & 3 & \\
        Column          & 2 & \checkmark\\
        Bootstrap       & 1 & \checkmark\\
        CTGAN           & 1 \\
        CopulaGAN       & 1 \\
        Uniform         & 1 & \checkmark\\
        DataDesigner    & 0 \\
    \bottomrule
    \end{tabular}
    \caption{Leaderboard showing number of datasets in which each synthesizer wins.}
    \label{tab:leaderboard}
    \vspace{-15pt}
\end{wraptable}

The front is recomputed from scratch every month, so it changes as new datasets and synthesizers are added. A new synthesizer added to the configuration appears in the plot in the next monthly run. If the new synthesizer improves the trade-off, it will appear on the front, while synthesizers that it dominates drop off the front. Upgrades or regressions in an existing synthesizer change its position in the same way. The results are marked with the run date, the number of datasets and the \sdgym version, so readers can follow how each synthesizer's standing changes over time.

\paragraph{Publication.}
The upload workflow creates three tables: a cumulative run table with win history and the Pareto plot data; a \synthesizer details table; and dataset details tabke. The workflow then commits them to the repository that hosts the website. That commit triggers a rebuild of the leaderboard, which then shows the new win table, Pareto front, \synthesizer cards and dataset descriptions. In normal operation, the only human role is to update the benchmark configuration, which is version-controlled in the repository.

\section{Evaluation Setup}
This section presents the evaluation setup of \sdgym benchmark results, alongside the synthesizers included in the benchmark, and datasets. 

\subsection{Setup}
Results presented in this paper are obtained from the October benchmark run of \sdgym. It was launched on Google Cloud Platform (GCP) totalling over 453 jobs, each job was launched on a 16-vCPU high-memory instance with one NVIDIA T4 GPU (16GB).

\subsection{Synthesizers}
The benchmark covers seventeen synthesizers, 12 for single-table and 5 for multi-table; Appendix~\ref{app:synthesizers} describes each one in more detail. For single-table synthesizers, \texttt{GaussianCopula} fits a parametric distribution to each column and models the dependencies between columns with a Gaussian copula~\citep{patki2016sdv}. \texttt{CTGAN} is a conditional generative adversarial network designed for tabular data~\citep{xu2019ctgan}. \texttt{TVAE} is a variational autoencoder adapted to tabular data~\citep{xu2019ctgan}. \texttt{CopulaGAN} combines classical statistical methods with a GAN-based network. \texttt{RealTabFormer} generates each row autoregressively as a sequence of tokens with a GPT-2 architecture~\citep{solatorio2023realtabformer}. \texttt{TabDDPM} is a denoising diffusion model for numerical and categorical features~\citep{kotelnikov2023tabddpm}. \texttt{XGC} extends the Gaussian copula synthesizer with a much larger set of column distributions. \texttt{Bootstrap} targets datasets with very few rows by bootstrapping the data before fitting an underlying synthesizer. \texttt{Segment} partitions the data into segments and fits a separate synthesizer to each one. \texttt{DataDesigner} wraps NVIDIA's Data Designer, a framework that combines statistical samplers and large language models~\citep{greco2026nemodatadesigner}. \texttt{Column} is a simple baseline that models and samples every column independently. \texttt{Uniform} is a trivial baseline that samples each column uniformly at random within the bounds or categories of the real data.

For multi-table data, \texttt{HMA} fits a Gaussian copula to each table and adds the parameters of each child model to its parent table to capture dependencies between tables~\citep{patki2016sdv}. \texttt{HSA} is a segment-based approach designed to scale to schemas with many tables. \texttt{Independent} is a baseline that models each table separately and ignores the dependencies between tables. \texttt{ClavaDDPM} extends TabDDPM to multi-table data, using learned cluster labels to guide the diffusion model of each child table~\citep{pang2024clavaddpm}. \texttt{MultiTableUniform} is the multi-table counterpart of the uniform baseline.

\subsection{Datasets}
The benchmark runs on 78 datasets: 9 single-table and 69 multi-table. The single-table datasets are standard tabular benchmarks with columns ranging between 15 and 59 and reaches 581,012 rows. The multi-table datasets were selected to cover a wide range of schema complexity and scale. They have between 2 and 68 tables, with up to 189 relationships, and 20 of them have more than one million rows. These datasets were collected from different sources, such as the UCI repository~\citep{kelly2023uci}, CTU Prague Relational Learning Repository~\citep{motl2015ctu}, RelBench~\citep{robinson2024relbench,gu2026relbenchv2}, and Kaggle competitions including MovieLens~\citep{harper2015movielens}.

\section{Results and Discussion} \label{sec:results}
In this section, we present the results of \sdgym on various synthesizers and datasets. We compare the performance of these methods qualitatively and computationally. The results presented in this section are from October 2026 benchmark run.

\subsection{Classical modeling techniques are powerful}
Classical methods from the 1960s, such as Copula~\citep{sklar1959copula}, were adapted to tabular data in \citet{patki2016sdv}, are powerful and can outperform deep learning techniques.

\begin{figure}[t!]
    \centering
    \includegraphics[width=0.66\linewidth]{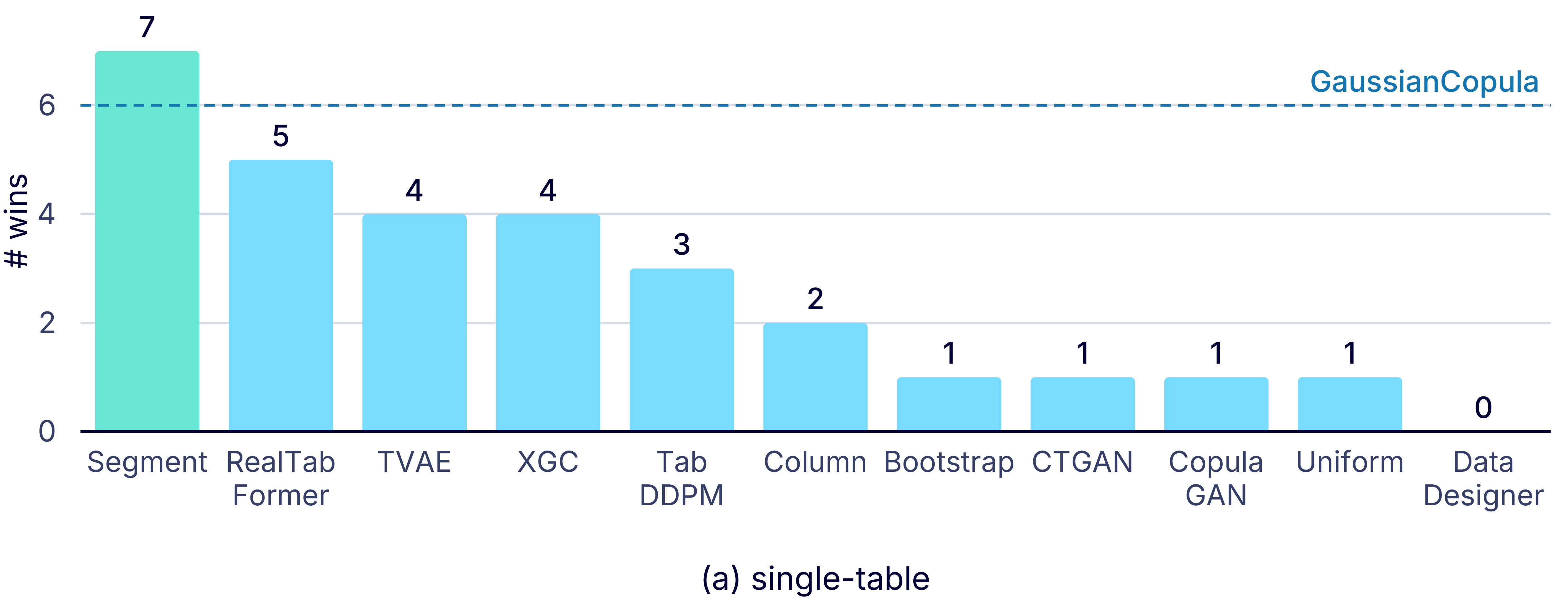}%
    \hspace{0.03\linewidth}%
    \includegraphics[width=0.305\linewidth]{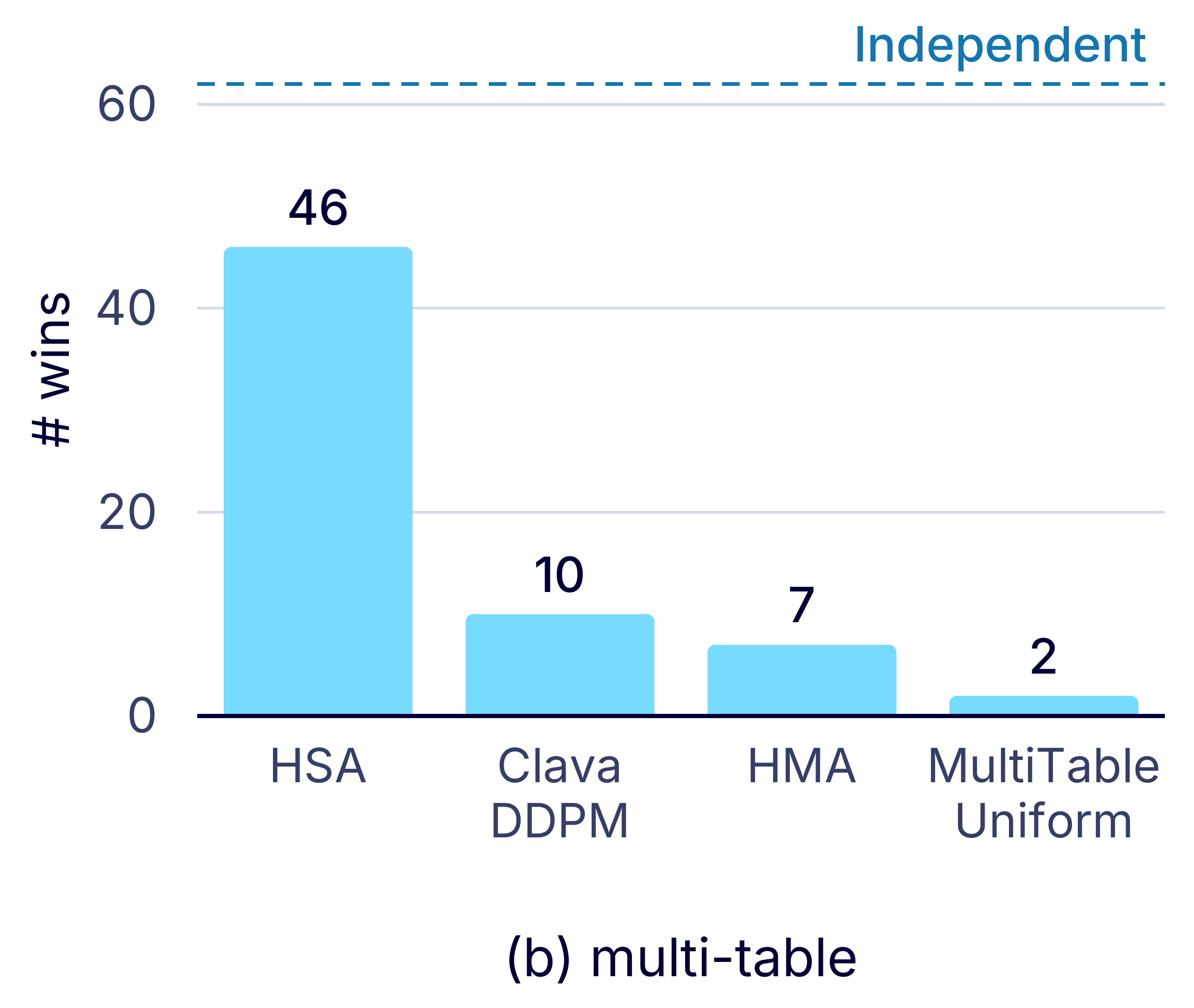}
    \caption{Number of wins for (a) single-table synthesizers (b) multi-table synthesizers. A win is determined per dataset if (1) it achieves a higher quality with less time than its competitors; (2) it beats the baseline \synthesizer.}
    \label{fig:wins}
\end{figure}

Figure~\ref{fig:wins} showcases the number of wins for every synthesizer in \sdgym. A synthesizer earns a \emph{win} on a dataset when two conditions hold: first, it is on the dataset's Pareto front: no other synthesizer has both a higher quality and a lower total time. Second, its quality score is at least that of the baseline on that dataset. \#wins is the number of datasets on which a synthesizer earns a win. The baseline is \texttt{GaussianCopula} for single-table data and \texttt{Independent} with Gaussian copula used as the internal model for multi-table data.

\noindent\textbf{Single-table.}
\texttt{GaussianCopula} wins on 6 out of the 9 datasets, and only \texttt{Segment} has more wins (7). The Gaussian copula is a classical statistical method that was introduced with SDV in 2016~\citep{patki2016sdv}, and every deep generative method released since then has fewer wins, with \texttt{RealTabFormer} having the third highest wins (5). The root-cause for the lack of win among deep learning based \mt{s} is attributed to cost rather than quality. \texttt{TVAE} and \texttt{RealTabFormer} reach a higher quality than \texttt{GaussianCopula} on 8 and 6 of the 9 datasets, by about 0.12 on average, but they take $31\times$ and $385\times$ as long over the whole run. At that cost they are often overtaken by a cheaper synthesizer.

\noindent\textbf{Multi-table.}
No synthesizer has more wins than the baseline. \texttt{Independent} wins on 62 of the 69 datasets, ahead of \texttt{HSA}, \texttt{ClavaDDPM} and \texttt{HMA}. \texttt{Independent} is a weak baseline to lose to. It fits a Gaussian copula to every table separately and does not learn any dependency between tables. The three other synthesizers all model those dependencies, and it gains them little. \texttt{HSA} reaches a higher quality than \texttt{Independent} on 46 datasets, and it is slower on all but 3 datasets, so \texttt{Independent} stays on the Pareto front. \texttt{HMA} and \texttt{ClavaDDPM} fail to complete on 44 and 49 of the 69 datasets respectively, and on the datasets they do complete their mean quality is below that of \texttt{Independent}.

\subsection{Pareto efficiency reveals that deep learning methods can give 10\% improvement but take at least $30\times$ more time}

\begin{figure}[!tbp]
  \centering
  \includegraphics[width=0.9\textwidth]{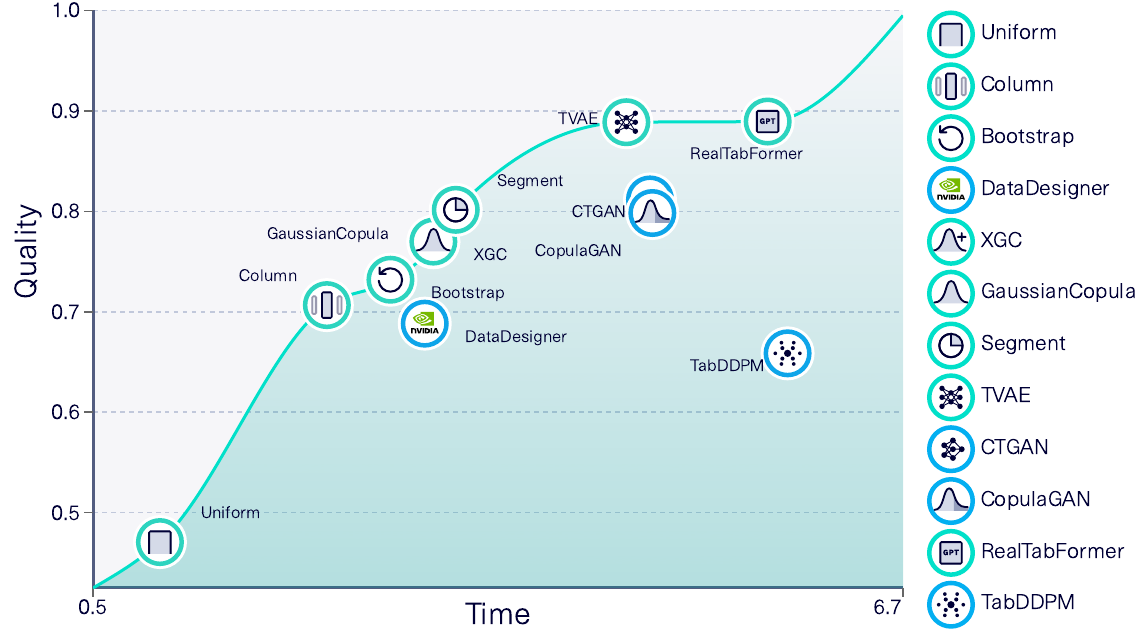}
  \caption{Pareto front for single-table synthesizers, comparing the
    quality-computation trade-off. Each point represents one synthesizer,
    plotted by its total time over all datasets ($\log_{10}$ scale) and
    its mean quality score. Teal rings mark synthesizers on the front,
    and blue rings mark dominated synthesizers.}
  \label{fig:single-table-pareto}
\end{figure}

\begin{figure}[!tbp]
  \centering
  \includegraphics[width=0.9\textwidth]{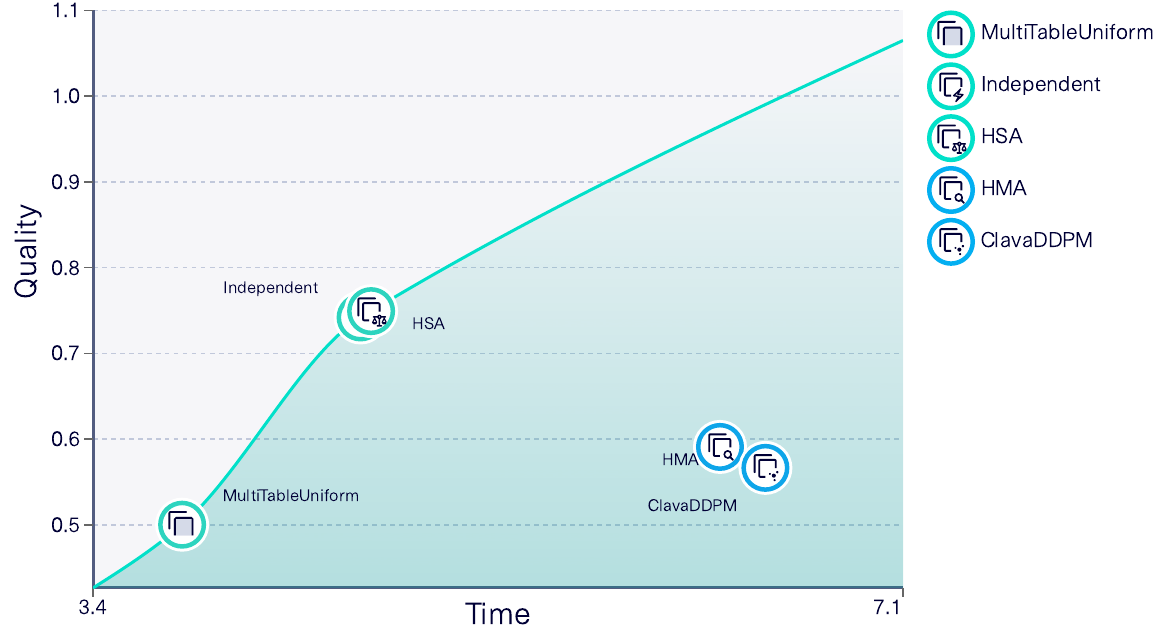}
  \caption{Pareto front for multi-table synthesizers, comparing the
    quality-computation trade-off. Each point represents one synthesizer,
    plotted by its total time over all datasets ($\log_{10}$ scale) and
    its mean quality score. Teal rings mark synthesizers on the front,
    and blue rings mark dominated synthesizers.}
  \label{fig:multi-table-pareto}
\end{figure}

Benchmarks of synthetic data generators usually rank synthesizers by quality and report computation time, if at all, as an auxiliary metric. \sdgym treats the two as equals. A synthesizer is judged by whether it is on the Pareto front of quality and time, that is, whether any other synthesizer is both better and faster. Figures ~\ref{fig:single-table-pareto}, ~\ref{fig:multi-table-pareto} show this front for each synthesizer's total time (sum)  and average quality over all datasets.

\begin{figure}[t!]
  \centering
  \includegraphics[width=0.46\linewidth]{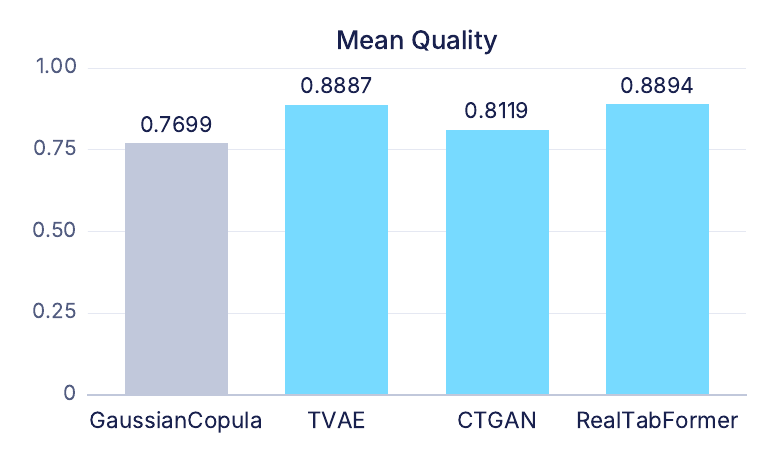}%
  \hfill
  \includegraphics[width=0.46\linewidth]{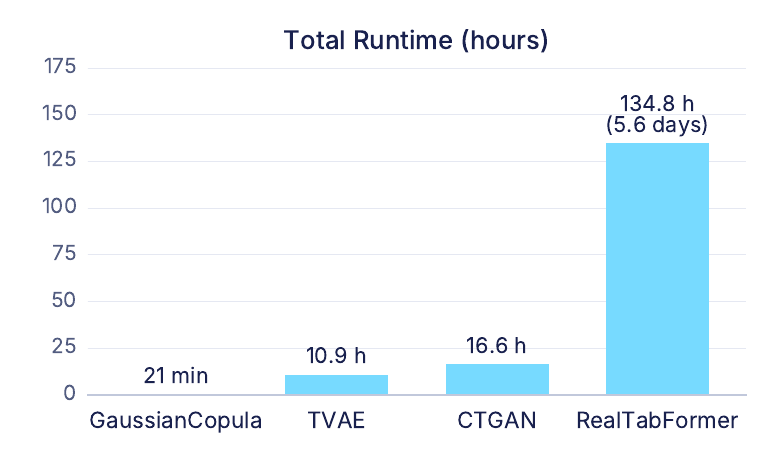}
  \caption{Mean quality and total runtime for selected SDGym synthesizers. Deep learning based methods provide upto 10\% improvement over classical \texttt{GaussianCopula} but take upto $31\times$ more time. Notably these methods use \texttt{GPUs} thus are expensive to run. }
  \label{fig:sdgym-quality-runtime}
\end{figure}

On single-table datasets, \texttt{Column} is the fastest synthesizer after the uniform baseline, and it still scores higher than NVIDIA's \texttt{DataDesigner}: 0.71 in about 3 minutes for all nine datasets, against 0.69 in about 9 minutes, respectively. The statistical methods \texttt{Bootstrap}, \texttt{XGC} and \texttt{GaussianCopula} sit close together, with scores of 0.73 to 0.77 in 9 to 21 minutes. The deep learning methods \texttt{TVAE} and \texttt{CTGAN} form a second group at the top right, with 0.889 in about 11 hours and 0.812 in about 16.5 hours. Figure~\ref{fig:sdgym-quality-runtime} further highlights this comparison. Deep learning methods tend to give higher quality, approximately $10\%$ more, but they take at least $30\times$ as long as \texttt{GaussianCopula}. More time does not always buy more quality either, for example, \texttt{RealTabFormer} takes more than five days and only matches \texttt{TVAE} in quality.

We observe similar results on the multi-table front. \texttt{Independent} and \texttt{HSA} reach 0.74 and 0.75, respectively, in quality. While \texttt{HMA} and \texttt{ClavaDDPM} end at 0.59 and 0.57 after multiple days of running, with a few timeout cases for exceeding the time budget. It's important to note that \texttt{ClavaDDPM} fails on many datasets, due to its lack of production quality code, we discuss this in Section~\ref{sec:production-quality}.

\subsection{Among deep learning techniques \tva is competitive}\label{tvae}
Among the deep learning-based techniques \ddpm, \ctg, \rtab, and \tva,
\tva provides the best synthetic data quality while still having a
reasonable runtime. It wins on 4 datasets when compared with \rtab.
Compared with \tva, \rtab provides an average quality score that is
only 0.079\% higher while taking $12.4\times$ as long overall.

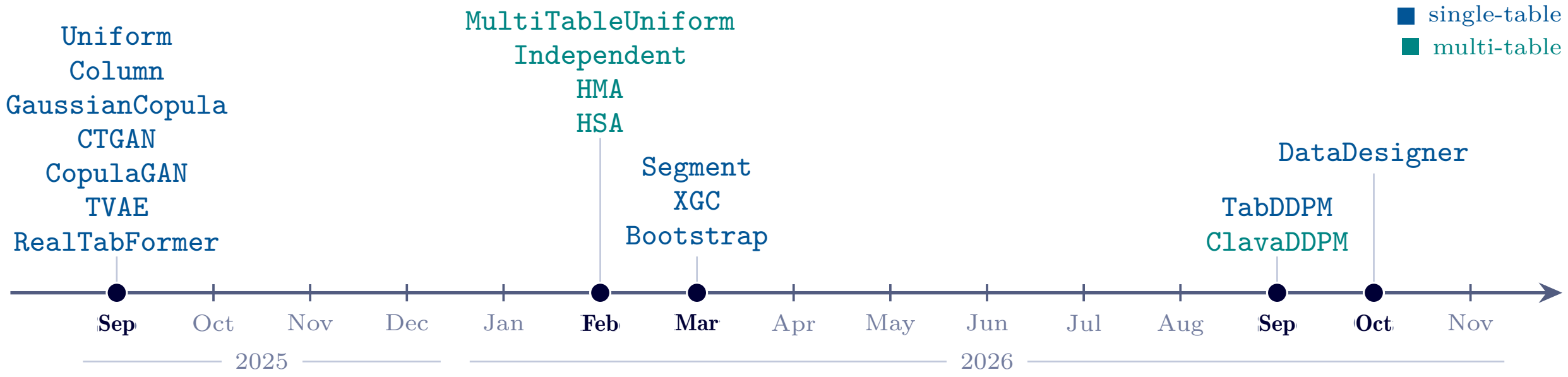
\begin{figure}[!t]
    \centering
\definecolor{dcBlue800}{HTML}{025596}     
\definecolor{dcTeal700}{HTML}{008583}     
\definecolor{dcMidnight950}{HTML}{000036}
\definecolor{dcMidnight700}{HTML}{525C80}
\definecolor{dcMidnight600}{HTML}{727C9E}
\definecolor{dcMidnight300}{HTML}{C1C8DB}

\providecommand{\timelinewidth}{\linewidth}
\providecommand{\sdgST}[1]{\textcolor{dcBlue800}{#1}}     
\providecommand{\sdgMT}[1]{\textcolor{dcTeal700}{#1}}     

\pgfmathsetlengthmacro{\sdgMonth}{(\timelinewidth)/16.05}

\begin{tikzpicture}[
    x=\sdgMonth, y=1cm,
    axis/.style={dcMidnight700, line width=1pt, -{Stealth[length=7pt, width=6pt]}},
    tick/.style={dcMidnight700, line width=0.7pt},
    stem/.style={dcMidnight300, line width=0.5pt},
    event/.style={circle, fill=dcMidnight950, draw=white, line width=0.6pt,
                  inner sep=0pt, minimum size=6pt},
    names/.style={anchor=south, align=center, inner sep=1.5pt,
                  font=\ttfamily\footnotesize},
    month/.style={anchor=north, inner sep=0pt, font=\scriptsize,
                  text=dcMidnight600},
    year/.style={fill=white, inner xsep=4pt, inner ysep=0pt,
                 font=\scriptsize, text=dcMidnight600},
  ]

  \draw[axis] (-1.1, 0) -- (14.95, 0);

  \foreach \x/\m in {0/Sep, 1/Oct, 2/Nov, 3/Dec, 4/Jan, 5/Feb, 6/Mar, 7/Apr,
                     8/May, 9/Jun, 10/Jul, 11/Aug, 12/Sep, 13/Oct, 14/Nov} {
    \draw[tick] (\x, -0.09) -- (\x, 0.09);
    \node[month] (m\x) at (\x, -0.22) {\m};
  }
  \foreach \x/\m in {0/Sep, 5/Feb, 6/Mar, 12/Sep, 13/Oct}
    \node[month, text=dcMidnight950, fill=white] at (\x, -0.22) {\textbf{\m}};

  \draw[stem] (-0.35, -0.72) -- (3.35, -0.72);
  \draw[stem] (3.65, -0.72) -- (14.35, -0.72);
  \node[year] at (1.5, -0.72) {2025};
  \node[year] at (9, -0.72) {2026};

  \draw[stem] (0, 0) -- (0, 0.38);
  \node[names] at (0, 0.38) {%
    \sdgST{Uniform}\\ \sdgST{Column}\\ \sdgST{GaussianCopula}\\
    \sdgST{CTGAN}\\ \sdgST{CopulaGAN}\\ \sdgST{TVAE}\\
    \sdgST{RealTabFormer}};

  \draw[stem] (5, 0) -- (5, 1.62);
  \node[names] at (5, 1.62) {%
    \sdgMT{MultiTableUniform}\\ \sdgMT{Independent}\\
    \sdgMT{HMA}\\ \sdgMT{HSA}};

  \draw[stem] (6, 0) -- (6, 0.38);
  \node[names] at (6, 0.38) {%
    \sdgST{Segment}\\ \sdgST{XGC}\\ \sdgST{Bootstrap}};

  \draw[stem] (12, 0) -- (12, 0.38);
  \node[names] at (12, 0.38) {%
    \sdgST{TabDDPM}\\ \sdgMT{ClavaDDPM}};

  \draw[stem] (13, 0) -- (13, 1.25);
  \node[names] at (13, 1.25) {%
    \sdgST{DataDesigner}};

  \foreach \x in {0, 5, 6, 12, 13} \node[event] at (\x, 0) {};

  \foreach \y/\c/\t in {2.90/dcBlue800/single-table, 2.58/dcTeal700/multi-table} {
    \node[anchor=east, inner sep=0pt, font=\scriptsize, text=\c] (lg) at (14.95, \y) {\t};
    \fill[\c] ([xshift=-9pt, yshift=-2.5pt]lg.west) rectangle ++(5pt, 5pt);
  }

\end{tikzpicture}
    \caption{Timeline of synthesizer introduction to the benchmark. \sdgym started with 7 single-table synthesizers; now there are 17 synthesizers including multi-table synthesizers that were introduced at different stages.}
    \label{fig:synthesizer-timeline}
\end{figure}

\subsection{Continuous integration is key to improving benchmarking}
Our continuous deployment allows us to integrate newer techniques and newer datasets as the library grows. The set of synthesizers grew from seven to seventeen as depicted in Figure~\ref{fig:synthesizer-timeline}. This is possible because \sdgym asks very little of a synthesizer. As of today, \sdgym integrated \mt{s} from four different distribution styles:
\begin{itemize}
    \item \textit{SDV synthesizers.} \sdgym creates a wrapper for every synthesizer class it finds in SDV and SDV-Enterprise, such as \texttt{XGC} or \texttt{HSA}, and becomes available immediately by name without any new code.
    \item \textit{Packaged libraries.} \texttt{ReaLTabFormer}~\citep{solatorio2023realtabformer} and \texttt{DataDesigner}~\citep{greco2026nemodatadesigner} are installed from PyPI as dependencies in \sdgym, and a wrapper class converts \sdgym{'s} tables and metadata into the library's own interface.
    \item \textit{Research libraries.} \texttt{TabDDPM}~\citep{kotelnikov2023tabddpm} and \texttt{ClavaDDPM}~\citep{pang2024clavaddpm} are published as research code on Github and not as installable packages, so their reference implementations are ported into \sdgym and adapted to arbitrary datasets. There are significant challenges to integrating synthesizers that are not production-ready, we detail it in Section~\ref{sec:production-quality}.
    \item \textit{Native implementations.} Simple baselines such as the \texttt{Column} and \texttt{Uniform} are directly implemented in \sdgym.
\end{itemize}

Every synthesizer is added to the integration tests and becomes available in the next release of \sdgym. 

\subsection{Realistic datasets are needed for benchmarking}
\begin{wrapfigure}{r}{0.34\textwidth}
    \centering
    \includegraphics[width=0.30\textwidth]{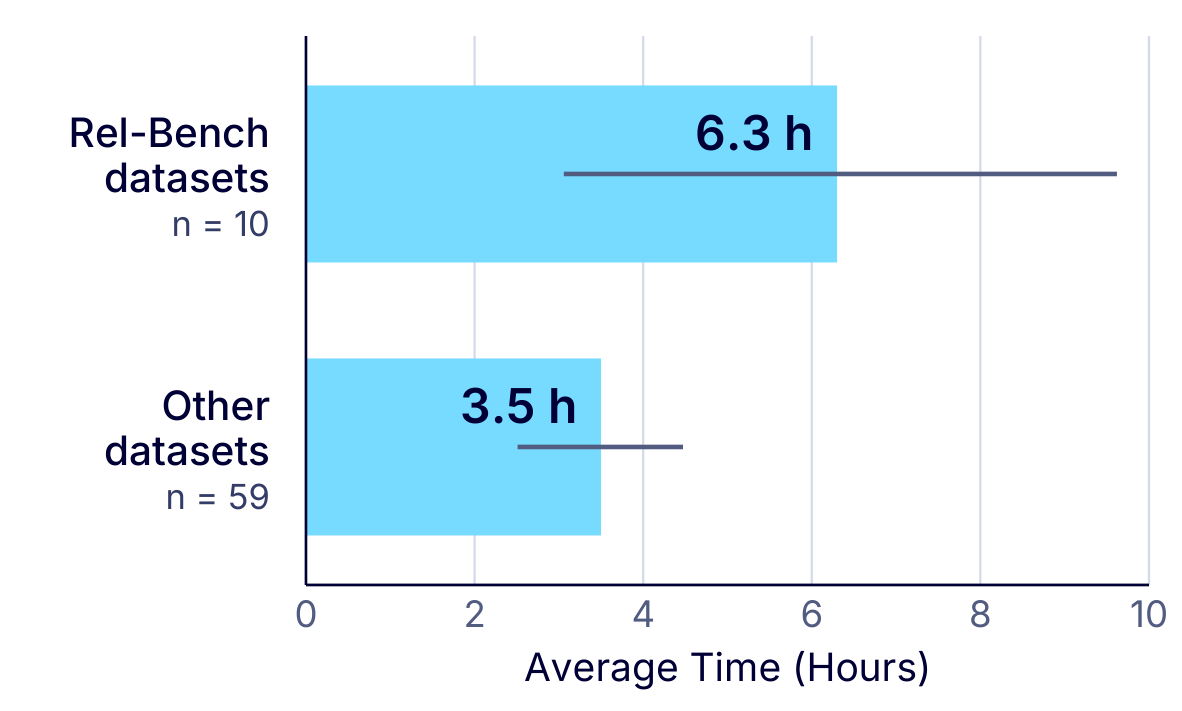}
    \caption{Comparing the average time required to train and sample synthesizers on RelBench and other datasets.}
    \vspace{-5pt}
    \label{fig:relbench_time}
\end{wrapfigure}
Datasets that are part of benchmarking must be scrutinized and vetted. Many datasets that are included in public benchmarks are limited in their number of tables or their dimensionality. 
For effective benchmarking, we need realistic datasets that resemble the complexity and scale of enterprise data. As part of that initiative, we integrate 10 datasets from the RelBench collection~\citep{robinson2024relbench, gu2026relbenchv2}. Figure~\ref{fig:relbench_time} compares the computational performance of the 10 Rel-Bench datasets against the remaining 59 datasets. Specifically, we notice that on average, the total time for a synthesizer to train and sample on RelBench is roughly double  the time it takes on all the other datasets. This shows that you can have many datasets in the benchmark, however, the results can be misleading if the datasets are not of realistic complexity.




\subsection{The cost of CPU \grm{s} is minuscule compared to GPU}

\begin{figure}[htbp]
  \centering
  \begin{subfigure}{\linewidth}
    \centering
    \includegraphics[width=\linewidth]{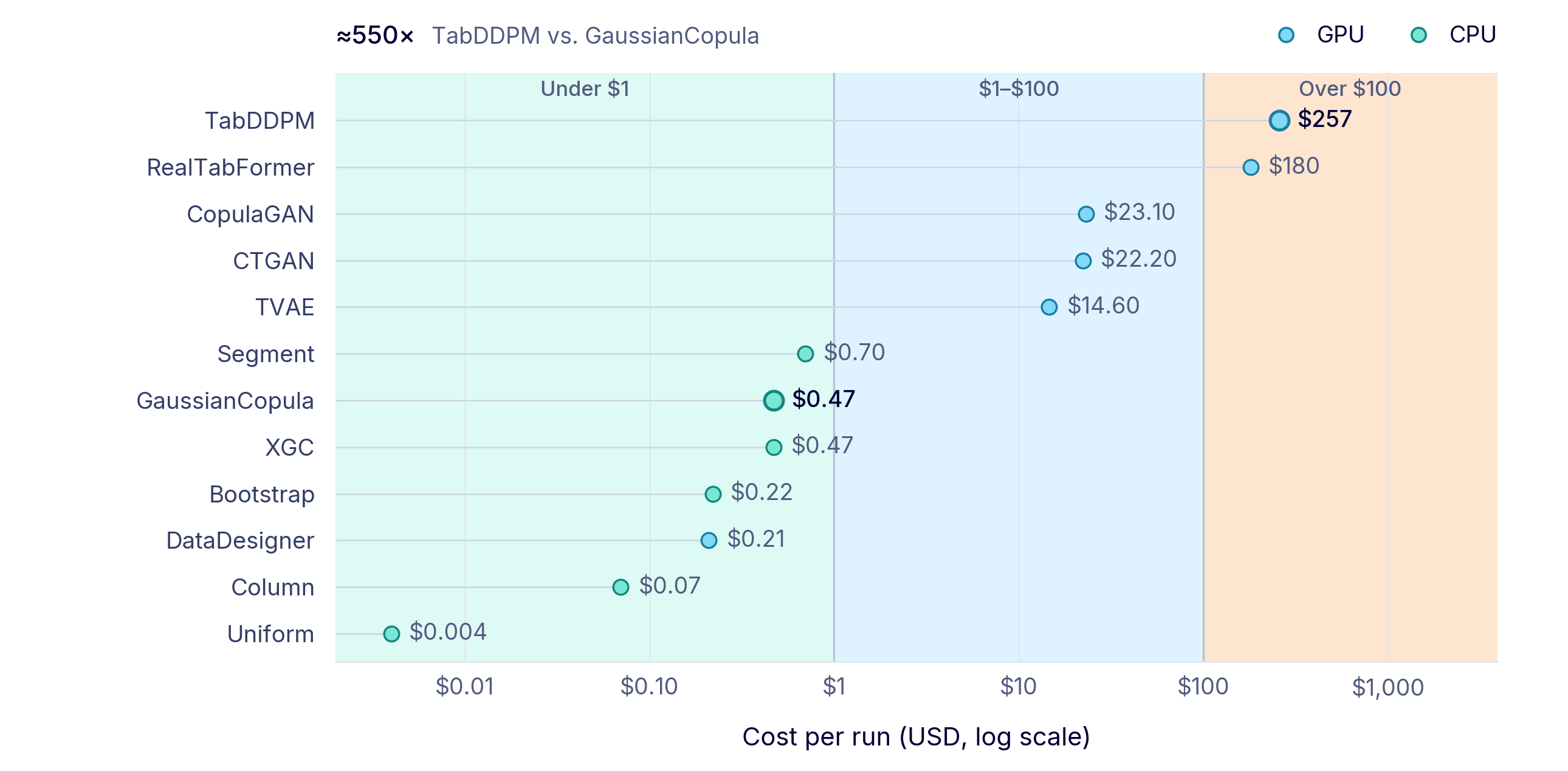}
    \caption{Single-table synthesizers.}
    \label{fig:sdgym-cost-single-table}
  \end{subfigure}

  \medskip

  \begin{subfigure}{\linewidth}
    \centering
    \includegraphics[width=\linewidth]{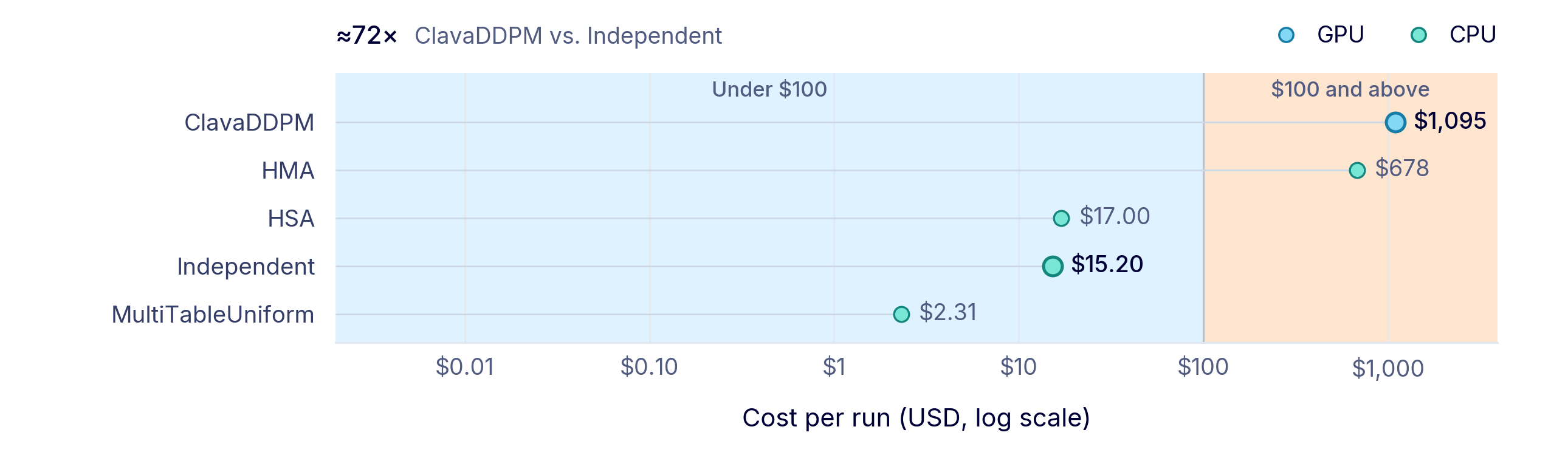}
    \caption{Multi-table synthesizers.}
    \label{fig:sdgym-cost-multi-table}
  \end{subfigure}

  \caption{SDGym cost per run in USD. Both panels use the same
    logarithmic scale. Shaded bands highlight cost ranges.}
  \label{fig:sdgym-cost-per-run}
\end{figure}

Figure~\ref{fig:sdgym-cost-per-run} shows what each single-- and multi-table synthesizer costs in one monthly run. All jobs were launched on the same configuration of the GCP instance: \texttt{n1-highmem-16} with a single GPU \texttt{nvidia-tesla-t4} and 300GB of disk space which costs \$$1.3375$/h~\footnote{The cost of the instance is available \url{https://cloud.google.com/products/compute/pricing/general-purpose}}. The same instance was launched whether the \grm is statistical or deep learning based for a fair comparison. The cost is then calculated as the total time the synthesizer spent on all datasets multiplied by the cost of the instance.

\noindent\textbf{Single-table.} Synthesizers fall into three groups: $\leq \$1$, $\leq \$100$, and $> 100$. CPU \synthesizer{s} are fast, always costing less than a dollar to benchmark. On the other hand, GPU \synthesizer{s} range between being within the mid-range and costing more than \$$100$, with \texttt{TabDDPM} and \texttt{RealTabFormer} being the most expensive. It is important to note that \texttt{TabDDPM} timed-out on two datasets in the benchmark, making the cost of the run really high. To put these numbers in perspective, deep learning based \synthesizer{s} together account for \$$497$ out of the \$$500$ spent. While \texttt{DataDesigner} is not a statistical \synthesizer, the cost was still low (\$$0.21$), which is discussed in Subsection~\ref{sec:datadesigner-discussion}.

\noindent\textbf{Multi-table.} Overall, one multi-table benchmark run costs \$$1,807$, the majority of the cost is concentrated on \texttt{ClavaDDPM} and \texttt{HMA}. Specifically, \texttt{ClavaDDPM} costs $72\times$ as much as \texttt{Independent} baseline. It is important to note that 11 and 5 jobs reached the timeout limit of \texttt{ClavaDDPM} and \texttt{HMA}, respectively, and each timeout job is charged about \$$128$. The timeouts do not explain the whole gap. On the 25 datasets that \texttt{HMA} completes, it costs \$$34$, against \$$0.58$ for \texttt{HSA} and \$$0.55$ for \texttt{Independent}, so it is about 60 times as expensive even when it succeeds.

\subsection{\texttt{DataDesigner} only asamples from a distribution}
\label{sec:datadesigner-discussion}
NVIDIA's \texttt{DataDesigner}~\citep{greco2026nemodatadesigner} can use a large language model, and yet it is one of the cheapest synthesizers in the benchmark. The reason is that, unlike the other synthesizers, it does not train a model on the real data. It generates data from a configuration that assigns a generator to every column, either a statistical sampler or a prompt to a language model, and the language model is used only for \textit{text} columns. None of the single-table datasets has a \textit{text} column, so no value in this benchmark is generated by a language model. Every column is instead sampled from a distribution chosen by its sdtype, and there is nothing to train. In effect, \texttt{DataDesigner} behaves like the \texttt{Column} synthesizer, which also samples every column independently and ignores the dependencies between columns. This explains why the two reach a similar average quality score.

\subsection{\texttt{Segment} and \texttt{GaussianCopula} dominate the remaining synthesizers}

\begin{figure}[htbp]
  \centering
  \includegraphics[width=\linewidth]{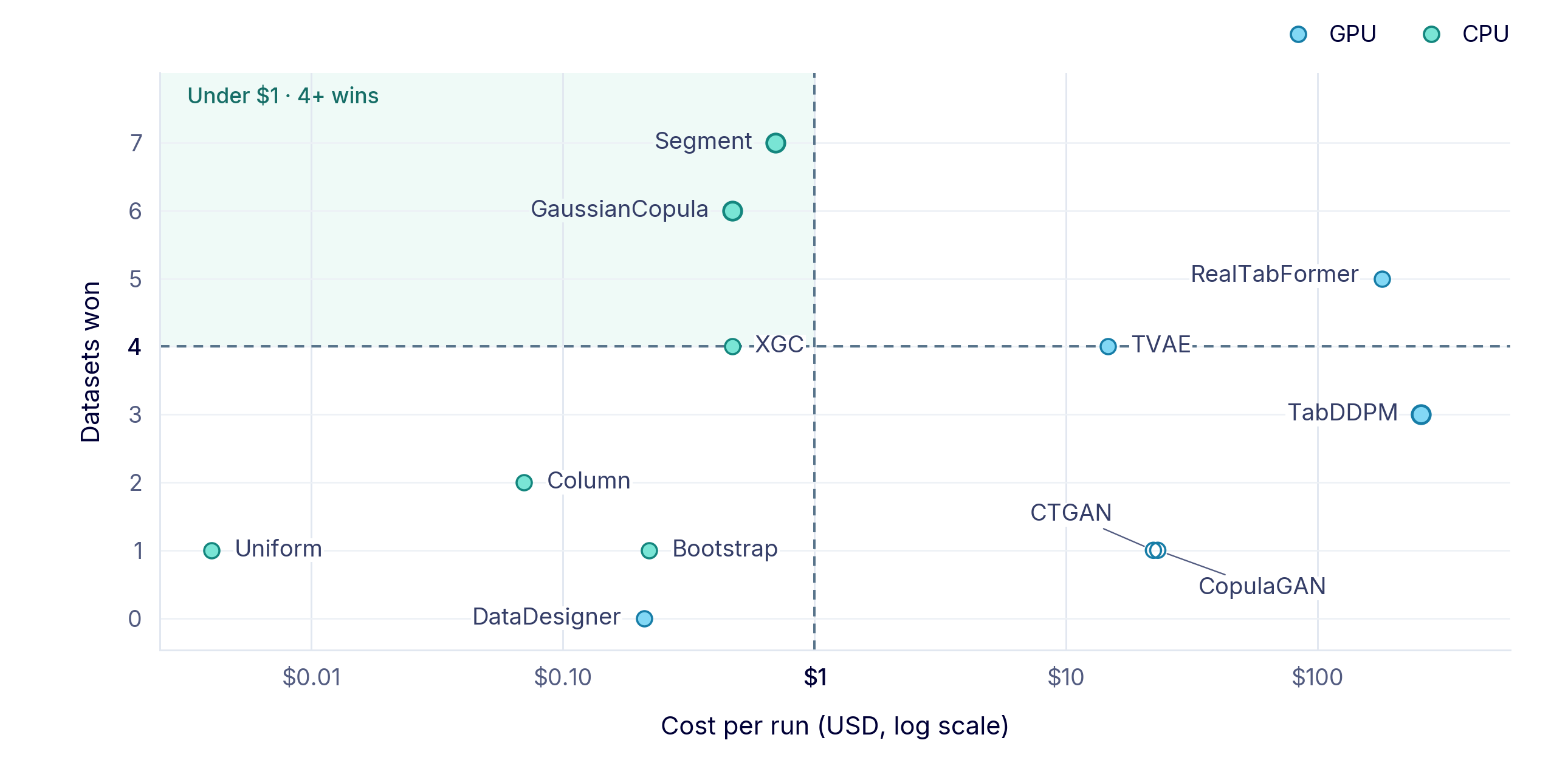}
  \caption{Single-table SDGym benchmark wins versus cost per run. The shaded region highlights synthesizers that won at least four datasets and cost less than \$1 per run. The cost axis is logarithmic.}
  \label{fig:sdgym-wins-vs-cost}
\end{figure}

Spending more does not buy more wins in this benchmark. Figure~\ref{fig:sdgym-wins-vs-cost} illustrates a quadrant plot that places synthesizers by what it costs and how many wins it achieved. The best quadrant to be in is the top left, where the cost is low and the wins are high; this is where \texttt{Segment} and \texttt{GaussianCopula} reside. No deep learning \grm reaches that region. The best deep learning result, the five wins of \texttt{RealTabFormer}, costs about 257 times as much as the seven wins of \texttt{Segment}.

For the tabular datasets evaluated in \sdgym, the most effective synthesizers are also among the cheapest, and a user should consider a statistical method first and pay for a deep \mt only when a specific dataset has shown that it is worth the cost.
\section{Lack of production quality}
\label{sec:production-quality}
Research papers propose novel approaches to generate synthetic data. These methods are not ready for integration into enterprise environments. They were not meant to be. They were research methods and research software created at a point in time. Our goal with \sdgym's is to put these implementations to the test and have a single source of comparison across variety of datasets. We faced several challenges when trying to integrate published paper's code into our system. We highlight these issues to emphasize that integrating these methods as viable methods for enterprise will require a significant production and engineering effort. 

\noindent\textbf{Uninstallable Software.}
As conferences promoted open accessibility of code, research authors now release their code to the community through Github. An example of this is \texttt{TabDDPM}~\footnote{\url{https://github.com/yandex-research/tab-ddpm}}, which models tabular data with diffusion methods. Their paper was cited more than 1,000 times and their code base has more than 500 stars. Ultimately, every person who aimed to use their implementation had to clone their repository, create a new environment, and install their requirement file. While this is straightforward to accomplish independently, it becomes a challenge when integrating it into an automatically running service like \sdgym. Since the code is not release on PyPI or Conda servers, we must also clone their code in order to integrate the software. This puts the burden of maintenance on \sdgym, which is not ideal.

\noindent\textbf{Unmaintained Software.}
The lifetime of these modeling techniques is highly dependent on the owner of the repository. After the paper is published, we see little effort in keeping the software up to date. Going back to the \texttt{TabDDPM} example, the code has not been updated in the last four years. Once the paper is published, there is hardly any motivation or incentive for authors to maintain the code. At some point, the python and dependency versions will become out of date and cannot be run with ease. 

\noindent\textbf{Brittle Code.}
When the intention in developing the method is to have it run once, on specific datasets, the resulted code will be brittle and not generalizable. We faced that challenge during the integration of \texttt{ClavaDDPM}~\footnote{\url{https://github.com/weipang142857/ClavaDDPM/tree/main}}, where the code made an undeclared assumption that every table in the dataset must have at least one categorical column. Because of that assumption, the code will not succeed on tables with only numerical values. As evident in Table~\ref{tab:october_sdgym_results} in Appendix~\ref{app:results}, \texttt{ClavaDDPM} failed on many datasets due to its fragility and flakiness in implementation.

\noindent\textbf{Addressing a Multitude of Data Types.}
Synthetic data requires careful consideration of data types. Most methods brush on this aspect. For example, \texttt{TabDDPM} considers a column to be either continuous or discrete. However, this does not delineate how ID or PII (Personally Identifiable Information) columns should be handled. These column types are integral to all datasets, especially when it comes to ID column. There is no clear way to handle these types without considering ad-hoc pre-- and post-processing techniques to have them synthesized.

\section{Conclusion}
\label{sec:conclusion}
We presented \sdgym, an open-source library and live benchmark for generative relational models (\grm{s}). Its first contribution is continuity. The benchmark has been launched every month for more than a year. Each benchmark run is started, collected, ranked and published by scheduled and automated workflows, removing the human barrier. Over these fifteen months the benchmark grew from seven synthesizers on 9 datasets to seventeen synthesizers on 78 datasets, and its 23 monthly runs add up to 2,787 jobs, each of which trains one synthesizer on one dataset and samples from it. 
Synthesizers range from classical to diffusion and LLM-based \mt{s}.
Across this range, no single synthesizer fits every dataset. Specifically, no synthesizer wins on all the datasets of either modality.
Wins are spread across classical and deep generative models: the deep generative models most often improve on the quality of a Gaussian copula need more than $30\times$ its computation.
The right synthesizer therefore depends on the dataset and on the computation that is available, and this answer changes as synthesizers are released and updated.

\section{Authors}
\label{sec:authors}
Sarah Alnegheimish, Frances Hartwell, Felipe Hofmann, Plamen Valentinov Kolev, Andrew Montanez, Romain Palazzo, Neha Patki, Kalyan Veeramachaneni, Roy Wedge

\section*{Acknowledgement}
We would like to thank Predrag Carapic, Iuliana Iftimie, Nemanja Vujic, Cara Giaimo, and Arash Akhgari for their support around our system \sdgym, and in writing this paper. We also thank Google Cloud Platform (\texttt{GCP}) for its generous credits program, which made this benchmarking possible.

\bibliographystyle{plainnat}
\bibliography{main}

\clearpage
\appendix
\appendix

\providecommand{\metric}[2]{%
  {\renewcommand{\arraystretch}{1}\begin{tabular}[c]{@{}l@{}}#1\\ \footnotesize(#2)\end{tabular}}}
\providecommand{\metricpair}[2]{%
  {\renewcommand{\arraystretch}{1}\begin{tabular}[c]{@{}l@{}}#1\\ #2\end{tabular}}}
\providecommand{\splitcell}[1]{%
  {\renewcommand{\arraystretch}{1}\begin{tabular}[c]{@{}l@{}}#1\end{tabular}}}

\section{Synthetic Data Generators}

\subsection{Formal Definition}
\noindent\textbf{Single-Table.}
Let $\mathcal{D}_{\text{real}} = \{x_i\}_{i=1}^{N}$ be a table of $N$ rows over $C$ columns.
We assume rows are drawn from an unknown distribution $P_{\text{real}}$ over a
domain $\mathcal{X} = \mathcal{X}_1 \times \cdots \times \mathcal{X}_C$.

The metadata $\mathcal{M}$ assigns each column a semantic data type (sdtype),
$\lambda_j = \mathcal{M}(j) \in \Lambda$, where $\Lambda$ is the set of supported sdtypes.
The sdtype determines the column domain:
\[
\mathcal{X}_j =
\begin{cases}
[a_j, b_j] \subseteq \mathbb{R} & \lambda_j = \texttt{numerical} \\[2pt]
\{v_{j,1}, \ldots, v_{j,K_j}\} & \lambda_j = \texttt{categorical} \\[2pt]
\{\texttt{False}, \texttt{True}\} & \lambda_j = \texttt{boolean} \\[2pt]
[t_j^{\min}, t_j^{\max}] \subseteq \mathbb{T} & \lambda_j = \texttt{datetime}
\end{cases}
\]
where integer-valued numerical columns are restricted to $[a_j, b_j] \subseteq \mathbb{Z}$,
$\mathbb{T}$ is the set of timestamps at a fixed resolution, and bounds are those observed
in $\mathcal{D}_{\text{real}}$. Although boolean is a categorical domain with $K_j = 2$,
it is a distinct sdtype in $\Lambda$. Columns with sdtype \texttt{id} (and PII sdtypes)
must take unique or format-constrained values; they are not modeled distributionally
but regenerated to satisfy these constraints.

$\mathcal{G}$ is a \mt trained on the real data,
\[
\hat\theta = \mathcal{G}(\mathcal{D}_{\text{real}}),
\]
yielding a generative distribution $P_{\hat\theta}$ over $\mathcal{X}$, from which synthetic
data are sampled:
\[
\mathcal{D}_{\text{synth}} = \{\tilde{x}_i\}_{i=1}^{\tilde N},
\qquad \tilde{x}_i \sim P_{\hat\theta},
\]
where $\tilde N$ need not equal $N$.

\noindent\textbf{Multi-Table.}
A relational dataset $\mathbf{D} = (\mathcal{D}^{(1)}, \ldots, \mathcal{D}^{(L)})$ consists
of $L$ tables, each with its own columns and domain $\mathcal{X}^{(\ell)}$. Tables are linked
by a set of relationships $\mathcal{R}$, where each $(p, j_p, q, j_q) \in \mathcal{R}$ states
that column $j_q$ of child table $q$ is a foreign key referencing primary-key column $j_p$
of parent table $p$. Each relationship imposes referential integrity:
\[
\{x_{j_q} : x \in \mathcal{D}^{(q)}\}
\subseteq \{x_{j_p} : x \in \mathcal{D}^{(p)}\}.
\]
The metadata $\mathcal{M}$ records per-table sdtypes, primary keys, and $\mathcal{R}$,
which together define a directed graph over the tables. Rows are no longer independent
across tables, so the target is a distribution over entire databases,
$P_{\text{real}}(\mathbf{D})$, including the number of child rows per parent row.
Synthetic databases $\mathbf{D}_{\text{synth}}$ must also satisfy referential integrity.

\section{Metrics}
\label{app:metrics}

Given $\mathcal{D}_\text{real}$ and $\mathcal{D}_\text{synth}$ with $N$ and $\tilde{N}$ rows, respectively. We define:
\begin{itemize}
    \item \textbf{Tables:} $T^{r}$ and $T^{s}$ denote a real table and its synthetic counterpart, with $n$ and $m$ rows (so $n = N$ and $m = \tilde{N}$).
    \item \textbf{Columns:} $r = (r_1, \dots, r_n)$ denotes a column of $T^{r}$ and $s = (s_1, \dots, s_m)$ the corresponding column of $T^{s}$. When two columns $a$ and $b$ of the same table are reference, $r^{a}, r^{b}$ and $s^{a}, s^{b}$ is used.
    \item \textbf{Rows:} and as in Section~\ref{sec:sdgeneration}, $x_i$ denotes a row of $T^{r}$ and $\tilde{x}_i$ a row of $T^{s}$.
\end{itemize}

We want to assess whether the synthetic version of the dataset (tables, columns, and rows) is valid according to its real definition, has the statistical properties present in its real counterpart, and is private.

\sdgym uses the SDMetrics~\footnote{\url{github.com/sdv-dev/SDMetrics}} library, which provides three classes of scores, all reported as scalar values within the range $[0, 1]$:
\begin{itemize}
    \item Diagnostic Score: checks structural validity properties of $\mathcal{D}_{\text{synth}}$, including range adherence, uniqueness of primary keys, referential integrity in multi-table settings, and absence of degenerate columns.
    \item Quality Score: compares the marginal and conditional distributions of $\mathcal{D}_{\text{synth}}$ relative to $\mathcal{D}_{\text{real}}$ across all columns and tables for multi-table datasets. In addition, it captures whether the synthetic data was successful at preserving column-pair trends and inter-table trends for multi-table datasets.
    \item Privacy Score: quantifies the degree to which synthetic rows are distinguishable from their nearest real neighbors.
\end{itemize}

We realize that a higher privacy score could compromise the quality, according to their definition, therefore, the balance between the two is a trade-off.
In the remainder of this section, we go through the details of each class.

\subsection{Diagnostic Metrics}
\label{app:diagnostic-metrics}

The Diagnostic Report runs basic checks on the validity and format of the synthetic data. The report is made of four properties: \textit{Data Validity}, \textit{Constraint Validity}, \textit{Data Structure} and, for multi-table datasets, \textit{Relationship Validity}. Each property is scored between $0$ and $1$ by one or more metrics, which are defined in Appendix~\ref{app:diagnostic-metrics}. The overall diagnostic score is reported as the average of the property scores.
 
\paragraph{Data Validity.}
This property checks that every column contains values that are valid for its type, for example: primary keys must be unique; numerical values must lie within the range observed in the real data; categorical values must belong to the categories observed in the real data, etc. Some columns receive more than one check; each check yields its own score, and the Data Validity score is the average of all of them.
 
\paragraph{Constraint Validity.}
This property checks whether the synthetic data follows the business logic of the dataset, expressed as a list of constraints. For each constraint, it measures the proportion of the synthetic data that satisfies it.
 
\paragraph{Data Structure.}
This property checks that each synthetic table has the same overall structure as its real counterpart, that is, the same columns with the same names and data types.
 
\paragraph{Relationship Validity.}
This property is only computed for multi-table datasets. For each primary-key/foreign-key relationship between a parent and a child table, it verifies
two items: (1) that every foreign key in the child table refers to an existing primary key in the parent table; (2) that the number of children of each parent stays within the range observed in the real data. 

Table~\ref{tab:diagnostic-metrics} lists the metrics behind each property of the Diagnostic Score. Each row is one metric. All diagnostic metrics are proportions: a score of $1$ means that all of the synthetic data passes the check, and a score of $0$ that none of it does. The Data Validity and Relationship Validity scores are the average of all the metric scores computed for the property.
 
\begin{table*}[t]
  \centering
  \small
  \renewcommand{\arraystretch}{1.5}
  \caption{Metrics used by the properties of the Diagnostic Score
  (Section~\ref{app:quality-metrics}).}
  \label{tab:diagnostic-metrics}
  \begin{tabular}{@{}>{\raggedright\arraybackslash}m{1.7cm} l >{\raggedright\arraybackslash}m{4.5cm} >{$\displaystyle}l<{$}@{}}
    \toprule
    \textbf{Property} & \textbf{Metric} & \textbf{Definition} & \multicolumn{1}{l}{\textbf{Formula}} \\
    \midrule
    \multirow{5}{=}{Data Validity}
      & \texttt{KeyUniqueness}
      & Proportion of synthetic key values that are not duplicated.
      & 1 - \frac{|D_s|}{m}, \text{ and } D_s \text{ is duplicated keys} \\ \addlinespace[4pt]
      & \texttt{BoundaryAdherence}
      & Proportion of synthetic values within the
        real minimum--maximum range.
      & \frac{1}{m}\sum_{i=1}^{m} \mathbbm{1}\!\left[\min(r) \le s_i \le \max(r)\right] \\ \addlinespace[4pt]
      & \splitcell{\texttt{DatetimeFormat}\\\texttt{Adherence}}
      & Proportion of synthetic values that follow the datetime format in the metadata.
      & \frac{1}{m}\sum_{i=1}^{m} \mathbbm{1}\!\left[s_i \text{ matches the datetime format} \right] \\ \addlinespace[4pt]
      & \texttt{CategoryAdherence}
      & Proportion of synthetic values that are categories of the real column.
      & \frac{1}{m}\sum_{i=1}^{m} \mathbbm{1}\!\left[s_i \in C_r\right] \\ \addlinespace[4pt]
      & \splitcell{\texttt{RegexFormat}\\\texttt{Adherence}}
      & Proportion of synthetic values that match the regular expression in the metadata.
      & \frac{1}{m}\sum_{i=1}^{m} \mathbbm{1}\!\left[s_i \text{ matches the regular expression} \right] \\
    \midrule
    \multirow{1}{=}{Constraint Validity}
      & \splitcell{\texttt{Constraint}\\\texttt{Adherence}}
      & Proportion of synthetic rows that satisfy the constraint.
      & \frac{1}{m}\sum_{i=1}^{m} \mathbbm{1}\!\left[\Tilde{x}_i \text{ satisfies the constraint}\right] \\
    \midrule
    Data Structure
      & \texttt{TableStructure}
      & Overlap between the real and synthetic columns, matched on name and data type.
      & \frac{\left|\mathcal{K}(T^{r}) \cap \mathcal{K}(T^{s})\right|}
             {\left|\mathcal{K}(T^{r}) \cup \mathcal{K}(T^{s})\right|}, \mathcal{K} \text{ is (name, sdtype)}\\
    \midrule
    \multirow{2}{=}{Relationship Validity}
      & \splitcell{\texttt{Referential}\\\texttt{Integrity}}
      & Proportion of synthetic foreign keys that refer to an existing primary key in the parent table (no orphan rows).
      & \frac{1}{k}\sum_{i=1}^{k} \mathbbm{1}\!\left[f_i \in K^{s}\right], K^{s} \text{ is primary keys} \\ \addlinespace[4pt]
      & \splitcell{\texttt{CardinalityBoundary}\\\texttt{Adherence}}
      & Proportion of synthetic parents whose number of
        children is within the real minimum--maximum range.
      & \frac{1}{m_P}\sum_{i=1}^{m_P} \mathbbm{1}\!\left[\min(\kappa^{r}) \le \kappa^{s}_i \le \max(\kappa^{r})\right] \\
    \bottomrule
  \end{tabular}
  \caption*{\footnotesize
  $\cdot$ For a discrete column, $C_r$ and $C_s$ are the sets of distinct values (categories) in $r$ and $s$.\\
  $\cdot$ $f = (f_1, \dots, f_k)$ is the foreign-key column of the synthetic child table.\\
  $\cdot$ For a parent-child relationship, the \emph{cardinality} of a parent row is the number of child rows whose foreign refers to it. We write $\kappa^{r} = (\kappa^{r}_1, \dots, \kappa^{r}_{n_P})$ and $\kappa^{s} = (\kappa^{s}_1, \dots, \kappa^{s}_{m_P})$ for the cardinalities of the $n_P$ real and $m_P$ synthetic parent rows.}
\end{table*}
 
\subsection{Quality Metrics}
\label{app:quality-metrics}
Table~\ref{tab:quality-metrics} lists the metrics behind each property of the Quality Score (Section~\ref{sec:quality}), in the same format as Table~\ref{tab:diagnostic-metrics}. Each quality metric compares a statistic of the real data with the same statistic of the synthetic data (a marginal distribution, a correlation, a joint distribution or a distribution of cardinalities) and returns a similarity score: $1$ means that the statistic is identical in both, and $0$ that it is as different as possible. Each property score is the average of the metric scores over all the columns, column pairs or relationships it covers.
 
\begin{table*}[t]
  \centering
  \small
  \renewcommand{\arraystretch}{1.5}
  \caption{Metrics used by the properties of the Quality Score
  (Section~\ref{sec:quality}).}
  \label{tab:quality-metrics}
  \begin{tabular}{@{}>{\raggedright\arraybackslash}m{1.7cm} l >{\raggedright\arraybackslash}m{5.0cm} >{$\displaystyle}l<{$}@{}}
    \toprule
    \textbf{Property} & \textbf{Metric} & \textbf{Definition} & \multicolumn{1}{l}{\textbf{Formula}} \\
    \midrule
    \multirow{2}{=}{Column Shapes}
      & \texttt{KSComplement}
      & Similarity of the marginal distributions,
        one minus the largest gap between the two CDFs.
      & 1 - \sup_{x} \left| F_r(x) - F_s(x) \right| \\ \addlinespace[4pt]
      & \texttt{TVComplement}
      & Similarity of the category frequencies, one minus their total variation distance.
      & 1 - \frac{1}{2}\sum_{\omega \in C_r \cup C_s} \left| p_r(\omega) - p_s(\omega) \right| \\
    \midrule
    \multirow{2}{=}{Column Pair Trends}
      & \splitcell{\texttt{Correlation}\\\texttt{Similarity}}
      & Similarity of the pair's correlation in the real and synthetic data applied column-wise. $\rho$ is the Pearson correlation coefficient.
      & 1 - \frac{\left|\rho(s^{a}, s^{b}) - \rho(r^{a}, r^{b})\right|}{2} \\ \addlinespace[4pt]
      & \splitcell{\texttt{Contingency}\\\texttt{Similarity}}
      & Similarity of the pair's joint frequencies when dealing with discretized columns.
      & 1 - \frac{1}{2}\sum_{\alpha \in C^{a}}\sum_{\beta \in C^{b}}
        \left| p_s(\alpha, \beta) - p_r(\alpha, \beta) \right| \\
    \midrule
    Cardinality
      & \splitcell{\texttt{CardinalityShape}\\\texttt{Similarity}}
      & Similarity of the distributions of the number of children per parent.
      & \texttt{KSComplement}(\kappa^{r}, \kappa^{s}) \\
    \midrule
    \multirow{2}{=}{Intertable Trends}
      & \splitcell{\texttt{Correlation}\\\texttt{Similarity},\\\texttt{Contingency}\\\texttt{Similarity}}
      & Pairs of columns from different tables, after joining each parent table
        with its child table: as in Column Pair Trends.
      & \text{as in Column Pair Trends} \\
    \bottomrule
  \end{tabular}
  \caption*{\footnotesize
  $\cdot$ For a numerical column, $F_r(x) = \frac{1}{n}\sum_{i=1}^{n}\mathbbm{1}[r_i \le x]$ and $F_s(x) = \frac{1}{m}\sum_{i=1}^{m}\mathbbm{1}[s_i \le x]$ are the empirical cumulative distribution functions.\\
  $\cdot$ For a discrete column, $p_r(\omega) = \frac{1}{n}\sum_{i=1}^{n}\mathbbm{1}[r_i = \omega]$ and $p_s(\omega) = \frac{1}{m}\sum_{i=1}^{m}\mathbbm{1}[s_i = \omega]$ are the relative frequencies of category $\omega$.\\
  $\cdot$ For a pair of discrete columns $a$ and $b$, $C^{a} = C_{r^{a}} \cup C_{s^{a}}$, $C^{b} = C_{r^{b}} \cup C_{s^{b}}$, and $p_r(\alpha, \beta) = \frac{1}{n}\sum_{i=1}^{n}\mathbbm{1}[r^{a}_i = \alpha,\, r^{b}_i = \beta]$ and $p_s(\alpha, \beta) = \frac{1}{m}\sum_{i=1}^{m}\mathbbm{1}[s^{a}_i = \alpha,\, s^{b}_i = \beta]$ are the joint relative frequencies.}
\end{table*}

\subsection{Privacy Metrics}
\label{sec:privacy}
Privacy metrics broadly capture the safety that synthetic data can provide and measure how much the synthetic data protects the real data it was trained on. Each metric is scored between $0$ and $1$, where $1$ means the most protection; the metrics are defined in Table~\ref{tab:privacy-metrics}. They fall into two groups.

\paragraph{Attribute Disclosure.}
These metrics simulate an attacker who knows the values of some columns of a real row and uses the synthetic data to guess the values of other, sensitive columns of that row. They measure how often the guess is wrong, relative to how often it would be wrong if the attacker had been given random data instead of synthetic data. An estimated version, computed on subsamples, is available for datasets that are too large for the exact computation.

\paragraph{Distance to Closest Record.}
These metrics measure how close each synthetic row is to its most similar real row. The first checks for overfitting: it compares the distance of the synthetic rows to the real data used for training with their distance to held-out real data that the synthesizer never saw. Synthetic data that is systematically closer to the training data suggests that the synthesizer has memorized it. The second compares the distance of the synthetic rows to the real data with the distance of random data, sampled within the range of the real data, to the same real data.

\begin{table*}[t]
  \centering
  \small
  \renewcommand{\arraystretch}{1.5}
  \caption{Privacy metrics (Section~\ref{sec:privacy})}
  \label{tab:privacy-metrics}
  \begin{tabular}{@{}>{\raggedright\arraybackslash}m{1.7cm} l >{\raggedright\arraybackslash}m{5.0cm} >{$\displaystyle}l<{$}@{}}
    \toprule
    \textbf{Group} & \textbf{Metric} & \textbf{Definition} & \multicolumn{1}{l}{\textbf{Formula}} \\
    \midrule
    \multirow{2}{=}{Attribute Disclosure}
      & \splitcell{\texttt{Disclosure}\\\texttt{Protection}}
      & Average safety of the real rows against an attacker who matches them to synthetic rows, relative to the protection of random data.
        An attacker knows some columns $Q$ of a real row and uses the synthetic data to guess its sensitive columns $Z$.
      & \begin{aligned}
        &\min\!\left(\frac{\mathrm{CAP}}{1 - \prod_{z \in Z} 1/|C_z|},\, 1\right),\\
        &\mathrm{CAP} = \frac{1}{|I|}\sum_{i \in I}\sigma_i
        \end{aligned} \\ \addlinespace[4pt]
      & \splitcell{\texttt{Disclosure}\\\texttt{ProtectionEstimate}}
      & \texttt{DisclosureProtection} (DP) averaged over $B$ random subsamples
        of the real and synthetic data ($1{,}000$ rows and
        $B = 10$ by default).
      & \frac{1}{B}\sum_{b=1}^{B}\mathrm{DP}\!\left(T^{r}_{b}, T^{s}_{b}\right) \\
    \midrule
    \multirow{2}{=}{Distance to Closest Record}
      & \splitcell{\texttt{DCROverfitting}\\\texttt{Protection}}
      & Proportion of synthetic rows that are closer to the training data than to
        held-out real data, rescaled so that $50\%$ or less scores $1$.
      & \begin{aligned}
          &\min\!\left(1,\; 2\left(1 - \frac{|S_r|}{|S_r| + |S_v|}\right)\right),\\
          &S_r = \{i : \mathrm{DCR}(\tilde{x}_i, T^{r}) < \mathrm{DCR}(\tilde{x}_i, T^{v})\}\\
          &S_v = \{1, \dots, m\} \setminus S_r
        \end{aligned} \\ \addlinespace[4pt]
      & \splitcell{\texttt{DCRBaseline}\\\texttt{Protection}}
      & Median distance of the synthetic rows to the real data, relative to the
        median distance of random data to the real data.
      & \min\!\left(1,\; \frac{\operatorname{median}_i \mathrm{DCR}(\tilde{x}_i, T^{r})}
                        {\operatorname{median}_i \mathrm{DCR}(u_i, T^{r})}\right) \\
    \bottomrule
  \end{tabular}
  \caption*{
  $\cdot$ For attribute disclosure, for a row $x_i$ of $T^{r}$, $\sigma_i$ is, among the rows of $T^{s}$ that are equal to $x_i$ on $Q$. $I$ is the set of rows $x_i$ for which at least one such row of $T^{s}$ exists, and $C_z$ is the set of categories of sensitive column $z$ in $T^{r}$.\\
  $\cdot$ $\mathrm{DCR}(x, T)$ is the distance between a row $x$ and its closest row in a table $T$. The distance between two rows is the average, over the columns, of the absolute difference divided by the range of the column in $T$ (numerical and datetime columns) or of the 0/1 mismatch (categorical and boolean columns). $T^{v}$ is a table of real data held out from training, and $u_1, \dots, u_m$ are rows sampled uniformly at random within the ranges of $T^{r}$.}
\end{table*}

\clearpage
\section{Architecture}
\label{app:architecture}

\subsection{Configuration file}
\label{app:config-file}
\begin{figure}
\centering
\footnotesize
\begin{tcolorbox}[
  colback=gray!5,
  colframe=gray!40,
  title=Config File Example,
  fonttitle=\bfseries,
  boxrule=0.5pt,
  arc=2pt,
  left=6pt,
  right=6pt,
  top=6pt,
  bottom=6pt
]

\begin{minted}{yaml}
modality: single_table
method_params:
  timeout: 345600  # four days per job
compute:
  service: gcp
  instance_type: n1-highmem-16
  boot_image: ...  # GCP image path
  root_disk_gb: 300
  gpu_type: nvidia-tesla-t4
  gpu_count: 1
instance_jobs:
  - synthesizers: [CTGANSynthesizer]
    datasets: [adult, census]
    output_destination: s3://my-bucket/sdgym/
\end{minted}

\end{tcolorbox}
\caption{Configuration file for \texttt{BenchmarkLauncher}}
\label{fig:config-file-benchmark-launcher}
\end{figure}

\sdgym configuration file, shown in Figure~\ref{fig:config-file-benchmark-launcher} is supplied to the Benchmark Launcher with four sections:
\begin{itemize}
    \item the modality: single-table or multi-table benchmark
    \item the parameters passed to the benchmark function, e.g. the timeout setting
    \item the virtual machine to use
    \item a list of instance jobs. Each instance job names a set of synthesizers, a set of datasets and the S3 location where the results are written
\end{itemize}

\clearpage
\section{Results}
\label{app:results}

\subsection{Overall Performance}
\begin{table}[t]
    \centering
    \caption{Average SDGym benchmark results across 69 multi-table datasets.}
    \label{tab:october_sdgym_results}
    \begin{tabular}{lrrrr}
        \toprule
        Synthesizer & Quality $\uparrow$ & Runtime (h) $\downarrow$ & Successful Runs & Success Rate (\%) \\
        \midrule
        HSA                 & 0.7493          & 12.715   & 67/69 & 97.1 \\
        Independent         & 0.7419          & 11.376   & 67/69 & 97.1 \\
        HMA                 & 0.5908          & 506.612  & 25/69 & 36.2 \\
        ClavaDDPM           & 0.5664          & 818.653  & 20/69 & 29.0 \\
        MultiTableUniform   & 0.5001          & 1.727    & 63/69 & 91.3 \\
        \bottomrule
    \end{tabular}
\end{table}
\begin{table}[t]
    \centering
    \caption{Average SDGym benchmark results across 9 single-table datasets.}
    \label{tab:october_sdgym_single_table_results}
    \begin{tabular}{lrrrr}
        \toprule
        Synthesizer & Quality $\uparrow$ & Runtime (h) $\downarrow$ & Successful Runs & Success Rate (\%) \\
        \midrule
        RealTabFormer   & 0.8894 & 134.834  & 9 & 100.00 \\
        TVAE            & 0.8887 & 10.889   & 9 & 100.00 \\
        CTGAN           & 0.8119 & 16.582   & 8 & 88.89 \\
        Segment         & 0.8015 & 0.522    & 9 & 100.00 \\
        CopulaGAN       & 0.7983 & 17.303   & 9 & 100.00 \\
        GaussianCopula  & 0.7699 & 0.350    & 9 & 100.00 \\
        XGC             & 0.7692 & 0.350    & 9 & 100.00 \\
        Bootstrap       & 0.7319 & 0.163    & 9 & 100.00 \\
        Column          & 0.7066 & 0.053    & 9 & 100.00 \\
        DataDesigner    & 0.6883 & 0.157    & 9 & 100.00 \\
        TabDDPM         & 0.6586 & 192.270  & 7 & 77.78 \\
        Uniform         & 0.4706 & 0.003    & 9 & 100.00 \\
        \bottomrule
    \end{tabular}
\end{table}

Table~\ref{tab:october_sdgym_results} and \ref{tab:october_sdgym_single_table_results} depict the average quality score and total runtime in hours of each synthesizer across all datasets.

\subsection{Monthly Changes}

\begin{figure}[htbp]
  \centering

  \includegraphics[
    width=\linewidth, trim={0 25bp 0 0}, clip
  ]{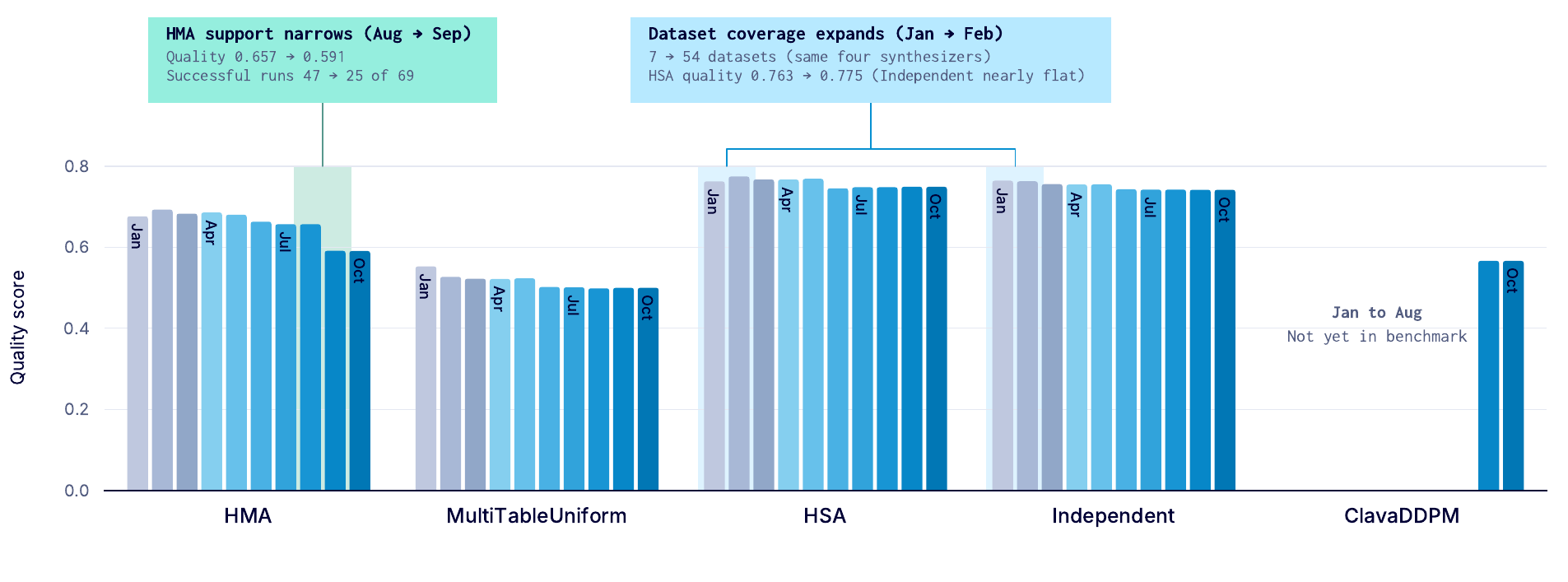}\par
  \vspace{-2pt}
  {\small\normalfont (a) monthly average quality score for each multi-table synthesizer\par}

  \medskip

  \includegraphics[
    width=\linewidth, trim={0 6bp 0 0}, clip
  ]{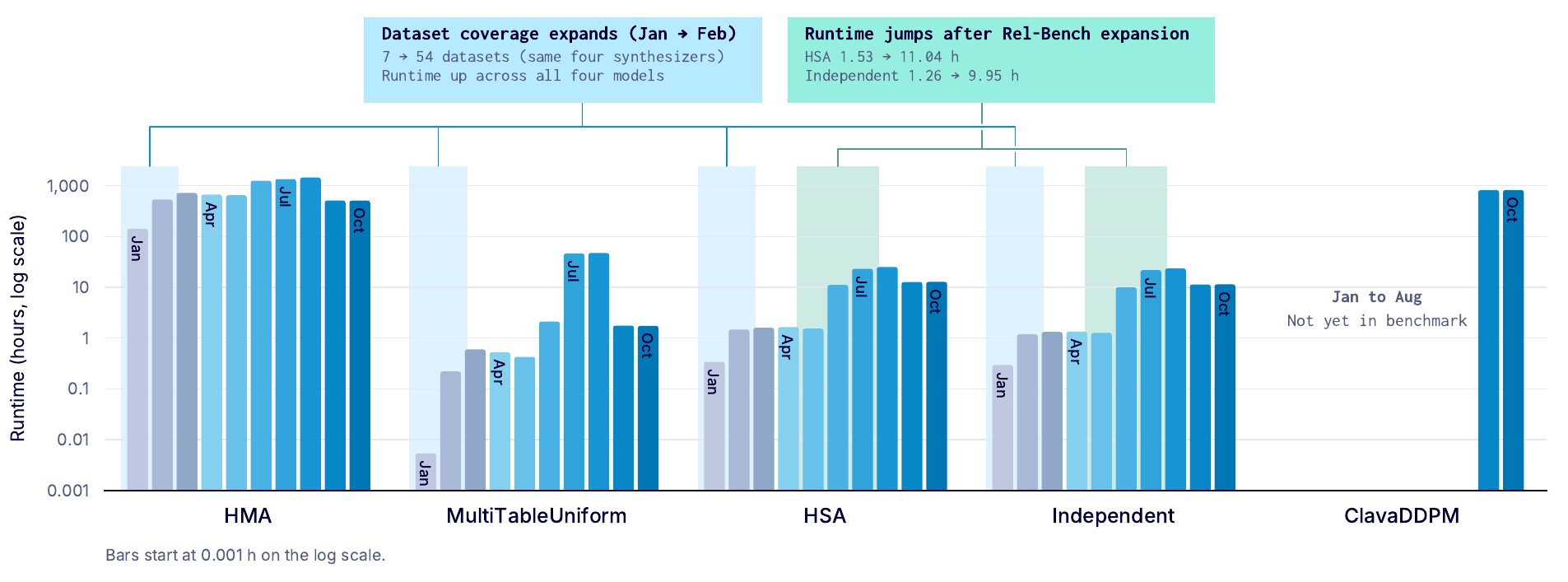}\par
  \vspace{-2pt}
  {\small\normalfont (b) monthly runtime (hours) for each single-table synthesizer\par}

  \caption{Monthly SDGym multi-table benchmark results from January to
    October 2026. Aggregate quality (top) and adjusted runtime in hours
    on a logarithmic scale (bottom).}\label{fig:sdgym-multi-table-history}
  \label{fig:sdgym-monthly-benchmark}
\end{figure}

Figure~\ref{fig:sdgym-multi-table-history} shows the progress of the synthesizers across multiple runs across months. Below, we summarize the clear changes in performance:
\begin{itemize}
    \item January $\rightarrow$ February: The benchmark expands from 7 to 54 datasets, while retaining the same four synthesizers. This changes the composition of the aggregate score and runtime. HSA's aggregate quality increases from about 0.763 to 0.775, while Independent's score changes very little. We can see that all synthesizers increased in runtime as the datasets included more tables.
    \item June $\rightarrow$ July: Additional datasets have been added, \texttt{rel-bench} datasets, which are complex and computationally expensive. HSA's aggregate adjusted runtime rises from about 1.53 to 11.04 hours, while Independent's rises from 1.26 to 9.95 hours.
    \item August $\rightarrow$ September: HMA's aggregate quality drops from about 0.657 to 0.591, and successful runs fall from 47 to 25 out of 69. This traces back to HMA stopping its support for schemas with more than five tables or relationship depth greater than two.
\end{itemize}

\clearpage

\section{Evaluation Setup}

\subsection{Synthesizers}
\label{app:synthesizers}

The benchmark covers seventeen synthesizers: 12 for single-table and 5 for multi-table datasets. They range from trivial baselines to classical statistical models, and deep generative models. The synthesizers are integrated by installing and calling their own library, others are wrapped by SDGym.

\noindent\textbf{Single-table Synthesizers:}
\begin{itemize}
    \item \textbf{\texttt{GaussianCopulaSynthesizer}.} A classical statistical method that fits a parametric distribution to each column and captures the dependencies between columns with a Gaussian copula~\citep{patki2016sdv}. It is fast to train and serves as the quality baseline for single-table wins.
    \item \textbf{\texttt{CTGANSynthesizer}.} A conditional generative adversarial network designed for tabular data~\citep{xu2019ctgan}. It uses mode-specific normalization for continuous columns and a conditional generator with training-by-sampling to handle imbalanced discrete columns.
    \item \textbf{\texttt{TVAESynthesizer}.} A variational autoencoder adapted to tabular data, introduced alongside CTGAN and using the same data preprocessing~\citep{xu2019ctgan}. It is trained by maximizing the evidence lower bound instead of an adversarial objective.
    \item \textbf{\texttt{CopulaGANSynthesizer}.} The Copula GAN Synthesizer uses a mix of classic, statistical and GAN-based deep learning methods to train a model and generate synthetic data.
    \item \textbf{\texttt{RealTabFormerSynthesizer}.} A transformer-based method that treats each row as a sequence of tokens and generates it autoregressively with a GPT-2 architecture~\citep{solatorio2023realtabformer}.
    \item \textbf{\texttt{TabDDPMSynthesizer}.} A denoising diffusion method for tabular data~\citep{kotelnikov2023tabddpm}. It applies Gaussian diffusion to numerical features and multinomial diffusion to categorical features, with a multilayer perceptron as the denoising network.
    \item \textbf{\texttt{XGCSynthesizer}.} An extension of the Gaussian Copula synthesizer that supports a much larger set of column distributions for higher-quality modeling.
    \item \textbf{\texttt{BootstrapSynthesizer}.} The BootstrapSynthesizer is a synthesizer specifically designed for datasets with very few rows, including tables that have more columns than rows. It  internally bootstraps the data, and then uses the bootstrapped data to build an underlying single-table synthesizer. 
    \item \textbf{\texttt{SegmentSynthesizer}.} A synthesizer for highly segmented data. It partitions the  data into segments and fits a separate single-table synthesizer to each one, so that every segment keeps its own patterns.
    \item \textbf{\texttt{DataDesignerSynthesizer}.} A wrapper around NeMo Data Designer, a configurable framework that combines statistical samplers, large language models and seed data to generate synthetic datasets~\citep{greco2026nemodatadesigner}.
    \item \textbf{\texttt{ColumnSynthesizer}.} A simple baseline that models every column on its own and samples the columns independently. It reproduces marginal distributions but ignores all dependencies between columns.
    \item \textbf{\texttt{UniformSynthesizer}.} A trivial baseline that samples each column uniformly at random within the bounds or categories observed in the real data. It is the reference generator used to adjust the scores of failed runs (Section~\ref{sec:live-app}).
\end{itemize}

\noindent\textbf{Multi-table Synthesizers:}
\begin{itemize}
    \item \textbf{\texttt{HMASynthesizer}.} The Hierarchical Modeling Algorithm~\citep{patki2016sdv}. It traverses the schema recursively, fits a Gaussian Copula to each table, and adds the parameters of each child model to the rows of its parent table so that dependencies between tables are learned.
    \item \textbf{\texttt{HSASynthesizer}.} The Hierarchical Segmentation Algorithm, a segment-based approach that models and samples related tables efficiently and is designed to scale to schemas with many tables.
    \item \textbf{\texttt{IndependentSynthesizer}.} A baseline that fits a single-table model to each table separately and does not model any dependency between tables. It is the quality baseline for multi-table wins.
    \item \textbf{\texttt{ClavaDDPMSynthesizer}.} An extension of TabDDPM to multi-table data~\citep{pang2024clavaddpm}. It learns cluster labels as latent variables that capture foreign-key relationships, and uses them to guide the diffusion model of each child table.
    \item \textbf{\texttt{MultiTableUniformSynthesizer}.} The multi-table counterpart of the Uniform synthesizer. It samples every column of every table uniformly at random while preserving the schema, and is the reference generator for multi-table runs.
\end{itemize}

\subsection{Datasets}
\label{app:datasets}
This appendix lists the 78 datasets used in the benchmark (Section~\ref{sec:results}): the 9 single-table datasets in Table~\ref{tab:datasets-single}, and the 69 multi-table datasets in Table~\ref{tab:datasets-multi}. \texttt{\# disc.} is the number of discrete columns whether its categorical, boolean, or ordinal and  \texttt{\# cont.} is the number of continuous columns such as  numerical columns; the remaining columns have other types, such as keys and datetimes. \texttt{\# rel.} is the number of relationships and \texttt{depth} is the number of tables on the longest parent-child chain of the schema. \texttt{size} is the size of the data in megabytes.

\begin{table*}[t]
  \centering
  \small
  \caption{Single-table datasets.}
  \label{tab:datasets-single}
  \begin{tabular}{@{}lrrrrr@{}}
    \toprule
    & \multicolumn{3}{c}{\textbf{Columns}} & & \\
    \cmidrule(lr){2-4}
    \textbf{Dataset} & \textbf{\# columns} & \textbf{\# disc.} & \textbf{\# cont.} & \textbf{\# rows} & \textbf{size} \\
    \midrule
    \texttt{adult} & 15 & 9 & 6 & 32{,}561 & 20.8 \\
    \texttt{alarm} & 37 & 37 & 0 & 20{,}000 & 33.4 \\
    \texttt{census} & 41 & 29 & 12 & 299{,}285 & 647.3 \\
    \texttt{child} & 20 & 20 & 0 & 20{,}000 & 24.5 \\
    \texttt{covtype} & 55 & 1 & 54 & 581{,}012 & 255.6 \\
    \texttt{expedia\_hotel\_logs} & 25 & 16 & 5 & 1{,}000 & 0.4 \\
    \texttt{insurance} & 27 & 27 & 0 & 20{,}000 & 24.8 \\
    \texttt{intrusion} & 41 & 4 & 37 & 494{,}021 & 266.1 \\
    \texttt{news} & 59 & 0 & 59 & 39{,}644 & 18.7 \\
    \bottomrule
  \end{tabular}
\end{table*}

\clearpage
{\footnotesize
\begin{longtable}{@{}lrrrrrrrrr@{}}
  \caption{Multi-table datasets.}\label{tab:datasets-multi}\\
    \toprule
    & \multicolumn{3}{c}{\textbf{Schema}} & \multicolumn{3}{c}{\textbf{Columns}} & & \\
    \cmidrule(lr){2-4} \cmidrule(lr){5-7}
    \textbf{Dataset} & \textbf{Tables} & \textbf{\# rel.} & \textbf{depth}
      & \textbf{Total} & \textbf{\# disc.} & \textbf{\# cont.} & \textbf{\# rows} & \textbf{\# cells} & \textbf{size} \\
    \midrule
    \endfirsthead
    
    \caption[]{Multi-table datasets (continued).} \\
    \toprule
    & \multicolumn{3}{c}{\textbf{Schema}} & \multicolumn{3}{c}{\textbf{Columns}} & & \\
    \cmidrule(lr){2-4} \cmidrule(lr){5-7}
    \textbf{Dataset} & \textbf{Tables} & \textbf{\# rel.} & \textbf{depth}
      & \textbf{Total} & \textbf{\# disc.} & \textbf{\# cont.} & \textbf{\# rows} & \textbf{\# cells} & \textbf{size} \\
    \midrule
    \endhead
    
    \midrule
    \multicolumn{9}{r}{\emph{Continued on next page}} \\
    \endfoot
    
    \bottomrule
    \endlastfoot
    \texttt{instacart} & 3 & 2 & 3 & 12 & 4 & 0 & 173{,}933 & 1{,}147{,}219 & 40.4 \\
    \texttt{MovieLens} & 6 & 5 & 2 & 19 & 4 & 2 & 32{,}231{,}279 & 117{,}158{,}536 & 969.2 \\
    \texttt{rel-amazon} & 3 & 2 & 2 & 15 & 4 & 1 & 15{,}000{,}713 & 95{,}248{,}014 & 10{,}786.2 \\
    \texttt{rel-arxiv} & 6 & 6 & 2 & 21 & 1 & 0 & 2{,}146{,}112 & 7{,}213{,}067 & 523.1 \\
    \texttt{rel-avito} & 8 & 11 & 3 & 42 & 7 & 2 & 20{,}679{,}117 & 124{,}006{,}289 & 2{,}754.6 \\
    \texttt{rel-event} & 5 & 7 & 3 & 129 & 10 & 102 & 41{,}328{,}337 & 365{,}421{,}893 & 4{,}578.5 \\
    \texttt{rel-f1} & 9 & 13 & 3 & 67 & 4 & 21 & 74{,}063 & 661{,}653 & 10.7 \\
    \texttt{rel-hm} & 3 & 2 & 2 & 37 & 30 & 2 & 16{,}664{,}809 & 88{,}178{,}845 & 2{,}009.0 \\
    \texttt{rel-ratebeer} & 13 & 21 & 6 & 221 & 69 & 40 & 13{,}787{,}005 & 223{,}378{,}432 & 9{,}343.5 \\
    \texttt{rel-salt} & 4 & 6 & 3 & 31 & 17 & 0 & 4{,}257{,}145 & 35{,}918{,}338 & 748.4 \\
    \texttt{rel-stack} & 7 & 10 & 3 & 51 & 10 & 0 & 4{,}247{,}264 & 31{,}260{,}102 & 2{,}679.7 \\
    \texttt{rel-trial} & 15 & 15 & 3 & 140 & 51 & 15 & 5{,}434{,}924 & 44{,}875{,}482 & 3{,}006.2 \\
    \texttt{rossmann} & 2 & 1 & 2 & 19 & 5 & 10 & 1{,}018{,}324 & 9{,}166{,}031 & 184.4 \\
    \texttt{Telstra} & 5 & 4 & 2 & 15 & 5 & 2 & 148{,}021 & 484{,}182 & 20.4 \\
    \texttt{walmart} & 3 & 2 & 2 & 20 & 3 & 12 & 429{,}805 & 2{,}206{,}265 & 40.0 \\
    \texttt{Accidents} & 3 & 3 & 3 & 43 & 24 & 14 & 1{,}463{,}093 & 27{,}416{,}714 & 1{,}029.1 \\
    \texttt{airbnb-simplified} & 2 & 1 & 2 & 22 & 15 & 2 & 5{,}751{,}408 & 36{,}642{,}958 & 2{,}058.6 \\
    \texttt{Atherosclerosis} & 4 & 3 & 2 & 198 & 0 & 193 & 12{,}781 & 827{,}971 & 7.2 \\
    \texttt{AustralianFootball} & 4 & 5 & 3 & 78 & 12 & 57 & 139{,}179 & 3{,}897{,}202 & 57.8 \\
    \texttt{Biodegradability} & 5 & 5 & 3 & 16 & 2 & 4 & 21{,}895 & 70{,}893 & 4.4 \\
    \texttt{Bupa} & 9 & 8 & 2 & 17 & 0 & 7 & 2{,}762 & 5{,}179 & 0.2 \\
    \texttt{Carcinogenesis} & 6 & 13 & 3 & 23 & 2 & 2 & 27{,}443 & 118{,}096 & 6.0 \\
    \texttt{Chess} & 2 & 1 & 2 & 46 & 39 & 4 & 2{,}052 & 31{,}114 & 1.8 \\
    \texttt{CORA} & 3 & 3 & 2 & 10 & 2 & 2 & 57{,}353 & 223{,}996 & 8.2 \\
    \texttt{Countries} & 4 & 3 & 2 & 68 & 9 & 53 & 22{,}318 & 1{,}241{,}033 & 17.8 \\
    \texttt{DCG} & 2 & 1 & 2 & 6 & 2 & 1 & 8{,}258 & 30{,}772 & 1.1 \\
    \texttt{Dunur} & 17 & 34 & 3 & 50 & 1 & 0 & 440 & 1{,}548 & 0.1 \\
    \texttt{Elti} & 11 & 20 & 2 & 32 & 1 & 0 & 1{,}352 & 5{,}043 & 0.3 \\
    \texttt{Facebook} & 2 & 2 & 2 & 266 & 262 & 0 & 10{,}173 & 172{,}739 & 1.9 \\
    \texttt{fake\_hotels} & 2 & 1 & 2 & 15 & 5 & 3 & 668 & 6{,}630 & 0.3 \\
    \texttt{fake\_hotels\_extended} & 2 & 1 & 2 & 19 & 3 & 3 & 668 & 9{,}262 & 0.4 \\
    \texttt{financial} & 8 & 8 & 4 & 55 & 14 & 21 & 1{,}079{,}680 & 10{,}672{,}552 & 336.5 \\
    \texttt{FNHK} & 3 & 2 & 2 & 26 & 7 & 10 & 2{,}113{,}275 & 15{,}000{,}520 & 409.6 \\
    \texttt{ftp} & 2 & 1 & 2 & 11 & 5 & 1 & 96{,}491 & 585{,}437 & 33.7 \\
    \texttt{genes} & 3 & 3 & 2 & 16 & 9 & 2 & 6{,}118 & 45{,}388 & 2.9 \\
    \texttt{got\_families} & 3 & 2 & 2 & 9 & 3 & 2 & 23 & 77 & $<$0.1 \\
    \texttt{Hepatitis\_std} & 7 & 6 & 2 & 29 & 2 & 14 & 12{,}927 & 84{,}613 & 1.0 \\
    \texttt{imdb\_ijs} & 7 & 6 & 2 & 25 & 9 & 3 & 5{,}647{,}694 & 21{,}737{,}597 & 857.1 \\
    \texttt{imdb\_MovieLens} & 7 & 6 & 2 & 27 & 5 & 9 & 1{,}249{,}411 & 4{,}900{,}585 & 114.7 \\
    \texttt{imdb\_small} & 7 & 6 & 2 & 25 & 9 & 4 & 4{,}395 & 19{,}024 & 0.8 \\
    \texttt{legalActs} & 5 & 5 & 2 & 35 & 18 & 8 & 1{,}754{,}397 & 16{,}287{,}911 & 774.0 \\
    \texttt{Mesh} & 29 & 33 & 2 & 41 & 0 & 2 & 2{,}700 & 4{,}749 & 0.2 \\
    \texttt{Mooney\_Family} & 68 & 189 & 3 & 202 & 0 & 0 & 4{,}425 & 13{,}103 & 0.8 \\
    \texttt{ID\_demo\_dataset} & 4 & 3 & 3 & 22 & 4 & 3 & 11{,}150 & 86{,}600 & 2.6 \\
    \texttt{MuskSmall} & 2 & 1 & 2 & 170 & 0 & 167 & 568 & 80{,}152 & 0.7 \\
    \texttt{mutagenesis} & 3 & 3 & 3 & 15 & 2 & 7 & 10{,}324 & 46{,}565 & 2.1 \\
    \texttt{nations} & 3 & 3 & 2 & 119 & 2 & 112 & 11{,}004 & 56{,}476 & 1.8 \\
    \texttt{NBA} & 4 & 5 & 3 & 33 & 4 & 20 & 1{,}219 & 18{,}665 & 0.2 \\
    \texttt{NCAA} & 9 & 19 & 3 & 112 & 14 & 72 & 202{,}305 & 3{,}393{,}922 & 50.8 \\
    \texttt{OMOP\_CDM\_dayz} & 39 & 171 & 9 & 432 & 108 & 51 & 39{,}000 & 432{,}000 & 26.5 \\
    \texttt{Pima} & 9 & 8 & 2 & 18 & 1 & 8 & 6{,}912 & 13{,}824 & 0.5 \\
    \texttt{PremierLeague} & 4 & 5 & 3 & 218 & 5 & 204 & 11{,}308 & 2{,}150{,}161 & 19.1 \\
    \texttt{PTE} & 38 & 39 & 3 & 97 & 25 & 9 & 29{,}850 & 119{,}212 & 5.8 \\
    \texttt{Pyrimidine} & 2 & 1 & 2 & 14 & 0 & 11 & 296 & 2{,}812 & $<$0.1 \\
    \texttt{restbase} & 3 & 3 & 3 & 12 & 5 & 2 & 19{,}297 & 86{,}610 & 3.6 \\
    \texttt{SalesDB} & 4 & 3 & 2 & 16 & 7 & 2 & 6{,}735{,}507 & 33{,}656{,}745 & 272.2 \\
    \texttt{Same\_gen} & 4 & 6 & 2 & 11 & 1 & 0 & 1{,}536 & 5{,}595 & 0.3 \\
    \texttt{SAP} & 4 & 3 & 3 & 42 & 9 & 27 & 3{,}841{,}029 & 18{,}607{,}516 & 504.9 \\
    \texttt{SAT} & 36 & 65 & 2 & 70 & 1 & 0 & 19{,}867 & 39{,}729 & 1.4 \\
    \texttt{Student\_loan} & 10 & 9 & 2 & 16 & 2 & 2 & 5{,}288 & 11{,}176 & 0.6 \\
    \texttt{Toxicology} & 4 & 5 & 3 & 12 & 3 & 0 & 36{,}922 & 128{,}735 & 8.4 \\
    \texttt{trains} & 2 & 1 & 2 & 13 & 6 & 4 & 83 & 690 & $<$0.1 \\
    \texttt{Triazine} & 2 & 1 & 2 & 15 & 0 & 12 & 1{,}302 & 14{,}880 & 0.2 \\
    \texttt{TubePricing} & 20 & 39 & 3 & 192 & 54 & 92 & 154{,}899 & 1{,}208{,}548 & 40.6 \\
    \texttt{university} & 5 & 4 & 2 & 19 & 1 & 9 & 171 & 747 & $<$0.1 \\
    \texttt{UTube} & 2 & 1 & 2 & 8 & 5 & 0 & 2{,}735 & 14{,}222 & 0.7 \\
    \texttt{UW\_std} & 4 & 4 & 2 & 14 & 4 & 2 & 712 & 2{,}838 & 0.1 \\
    \texttt{WebKP} & 3 & 3 & 2 & 8 & 2 & 0 & 81{,}850 & 244{,}673 & 22.8 \\
    \texttt{world} & 3 & 2 & 2 & 25 & 11 & 9 & 5{,}302 & 28{,}900 & 1.3 \\
\end{longtable}
}

\end{document}